\documentclass{article} 
\usepackage{iclr2027_conference,times}

\usepackage{amsmath,amsfonts,bm}

\def\eqref#1{equation~\ref{#1}}
\def\Eqref#1{Equation~\ref{#1}}

\def\1{\bm{1}}

\DeclareMathAlphabet{\mathsfit}{\encodingdefault}{\sfdefault}{m}{sl}
\SetMathAlphabet{\mathsfit}{bold}{\encodingdefault}{\sfdefault}{bx}{n}

\usepackage{hyperref}
\usepackage{url}

\usepackage{amsthm}

\newtheorem{theorem}{Theorem}
\newtheorem{lemma}{Lemma}

\usepackage{amsmath}
\usepackage{amssymb}

\usepackage{xcolor}

\usepackage{booktabs}
\usepackage{colortbl}
\usepackage{wrapfig}

\definecolor{bestbg}{RGB}{220,232,245}
\definecolor{secondbest}{RGB}{239,245,250}

\usepackage{subcaption}

\usepackage{refcount}

\usepackage{graphicx}
\usepackage{booktabs}

\usepackage{multirow}
\usepackage{caption}

\usepackage{tabularx}
\usepackage{array}
\usepackage{booktabs}
\usepackage{pifont}

\newif\ifshowrevision
\showrevisionfalse  

\newcommand{\rev}[1]{%
    \ifshowrevision
        \textcolor{blue}{#1}%
    \else
        #1%
    \fi
}

\newcommand{\revfigbox}[1]{%
    \ifshowrevision
        \fcolorbox{blue}{white}{%
            \begin{minipage}{\dimexpr\linewidth-2\fboxsep-2\fboxrule\relax}
                #1
            \end{minipage}%
        }%
    \else
        #1%
    \fi
}

\newenvironment{revblock}
{%
    \ifshowrevision
        \color{blue}%
    \fi
}
{}

\newcommand{\origcell}[1]{\cellcolor{gray!12}#1}
\newcommand{\score}[2]{#1\,{\scriptstyle\pm\,#2}}
\newcommand{\bestscore}[2]{\mathbf{#1}\,{\scriptstyle\pm\,#2}}

\title{Back to State: Explicit Physical State World Models for Continuous Control}

\author{
Youyuan Long\textsuperscript{$\dagger$\,1},\enspace
G\"okhan Solak\textsuperscript{1},\enspace
Heng Zhang\textsuperscript{2},\enspace
Arash Ajoudani\textsuperscript{1} \\
\textsuperscript{1}Italian Institute of Technology
\quad
\textsuperscript{2}Carnegie Mellon University
}

\iclrfinalcopy 
\begin{document}

\maketitle

\begingroup
\renewcommand{\thefootnote}{\fnsymbol{footnote}}
\footnotetext[2]{Corresponding author: \texttt{youyuan.long@iit.it}}
\endgroup

\begin{abstract}
Temporal difference learning for model predictive control (TD-MPC) and its recent variants achieve strong continuous control performance by learning task-oriented latent dynamics and performing short-horizon planning entirely in latent space. 
For state-based control, however, this removes the physical semantics from imagined trajectories and makes physical state predictions unavailable for deployment-time objectives.
Prior work has attempted to recover explicit state predictions from latent world models, but reconstruction-based approaches can suffer substantial performance degradation on challenging high-dimensional continuous control tasks. 
In this work, we introduce State TD-MPC (S-TD-MPC), which directly propagates the normalized physical state while augmenting it with learned latent features recomputed at each imagined step, providing explicit physical state predictions while retaining strong representation capacity. We further align value learning with MPC through MPC-based Bellman targets and introduce \textit{reanalysis via Bellman target bounds} to refresh stale planner targets selectively. Beyond the training objective, we study three capabilities enabled by explicit state predictions: zero-shot transfer across tasks with shared dynamics, deployment-time state constraints, and analytic reward evaluation during training. 
Experiments on challenging continuous control tasks show that S-TD-MPC matches the performance of state-of-the-art methods in the TD-MPC family, achieving an average return 2.2\% higher than the strongest baseline, while enabling these constraint-aware and transferable control capabilities.
Code, videos, and supplementary materials are available on our \href{https://longyouyuan.github.io/back-to-state/}{project page}.
\end{abstract}

\section{Introduction}

World models have become a powerful tool for sample-efficient continuous control by allowing agents to reason about future actions before interacting with the environment \citep{ha2018world, m2023model}. TD-MPC \citep{hansen2022temporal} established an effective framework that combines short-horizon model predictive control (MPC) with temporal-difference value learning, and TD-MPC2 \citep{hansen2024td} substantially improved its robustness and scalability across challenging tasks. A central design choice in this line of work is to encode observations into a task-oriented latent representation and perform imagined rollouts entirely in that latent space.

Latent dynamics are natural for high-dimensional and unstructured observations such as images \citep{hafner2019learning, hafner2019dream, watter2015embed, lee2020stochastic}. Their necessity is less clear in state-based control, where observations are already compact, Markovian, and physically meaningful, such as joint configurations, velocities, and contacts. Encoding these quantities into an unconstrained latent representation can be highly effective for control, but removes their direct physical semantics from imagined trajectories. Previous work has attempted to recover the original state through an additional decoder. Such reconstruction has achieved comparable performance on relatively simple control tasks \citep{matthies2023model}, but has been reported to degrade performance on more challenging high-dimensional control domains and, in some cases, hinder learning altogether \citep{hansen2022temporal, zhao2023simplified, scannell2025discrete}. This leaves an important practical gap within the TD-MPC family: a world model that provides explicit physical-state predictions while retaining the strong control performance achieved by state-of-the-art methods in this family.

We introduce State TD-MPC (S-TD-MPC), a world-modeling approach built on the TD-MPC family of algorithms that explicitly predicts the environment state while retaining learned latent features. Instead of replacing the environment state with a learned latent variable, our world model directly propagates the physical state and augments it with nonlinear latent features that are recomputed from the predicted state at every imagined step. Reward, value, and policy models jointly use the physical state and these learned features, retaining expressive representations while keeping imagined trajectories explicitly grounded in the environment state. We further align value and policy learning with MPC through MPC-based Bellman targets and Reanalysis via Bellman Target Bounds, together with theoretical analyses of the resulting value backups. 

Beyond control performance, explicit state prediction also enables quantities defined in the physical state space to be used directly during planning. We study this through analytic rewards, state-dependent constraints introduced at test time, and transfer between tasks that share the same dynamics but differ in their objectives. Such downstream uses of explicit state predictions have been comparatively underexplored in reconstruction-based extensions of TD-MPC \citep{matthies2023model,zhao2023simplified,scannell2025discrete}. Our focus is whether these capabilities can be achieved while retaining the strong control performance of modern TD-MPC.




\section{Related work}

\paragraph{TD-MPC and search-based continuous control.} TD-MPC combines latent world model learning with short-horizon MPC and temporal-difference value learning, forming a strong family of methods for continuous control \citep{hansen2022temporal,hansen2024td}. Several recent works improve the interaction between planning and learning. BMPC trains the policy to imitate an MPC expert and uses the resulting policy to guide subsequent planning \citep{wang2025bootstrapped}; TD-M(PC)$^2$ regularizes the learned policy to reduce the mismatch between planner-generated data and policy-based value learning \citep{lin2025td}; and BOOM introduces explicit behavior alignment between the policy and online planner \citep{zhan2026bootstrap}. Other work focuses on the planning procedure itself, including gradient-based trajectory optimization in Dream-MPC \citep{spieler2026dream} and uncertainty- and rollout-aware planning objectives in EfficientTDMPC \citep{evers2026efficienttdmpc}. The TD-MPC framework has also been extended to settings such as massively multitask learning \citep{hansen2026learning}, time-aware dynamics \citep{nhu2025time}, and visual generalization \citep{yang2023movie}. Of particular relevance to our experiments, MRS.Q \citep{chang2026surprising} builds on a TD-MPC2-style latent dynamics model with short-horizon MPPI, but focuses on search-induced value overestimation and mitigates it using aggressive minimization over a Q-function ensemble. We therefore include MRS.Q as a strong search-based baseline.

\paragraph{World model representations and state reconstruction.}
Model-based RL methods differ in the representation used for predicting dynamics. Latent world models such as PlaNet and Dreamer learn stochastic latent dynamics for planning or policy learning \citep{hafner2019learning,hafner2019dream}, while TD-MPC learns a task-oriented latent representation through temporal consistency \citep{hansen2022temporal}. Several TD-MPC-related works have additionally studied reconstructing the original state or observation from the latent representation, but such reconstruction has been reported to perform poorly on more challenging high-dimensional control tasks \citep{matthies2023model,zhao2023simplified,scannell2025discrete}. 
In contrast, another line of model-based RL directly learns transitions in the environment state space, including PILCO \citep{deisenroth2011pilco}, neural-network dynamics with MPC \citep{nagabandi2018neural}, PETS \citep{chua2018deep}, MBPO \citep{janner2019trust}, and recent stochastic multimodal models such as WIMLE \citep{aghabozorgi2026wimle}. 
Our approach lies between these two designs: it directly propagates the physical state while retaining learned latent features for nonlinear representation capacity.

\paragraph{Downstream uses of learned dynamics.}
A key advantage of model-based control, particularly MPC, is the ability to modify the cost function and impose state or action constraints directly at planning time \citep{garcia1989model, mayne2000constrained}. Learned dynamics models extend this flexibility by allowing such objectives and constraints to be evaluated on predicted trajectories \citep{andersson2015model,sikchi2022learning, berkenkamp2017safe, hewing2020learning}.
Another related direction studies transfer across tasks that share common dynamics. Prior work has considered reinforcement learning transfer when the transition dynamics remain fixed and only the reward changes \citep{laroche2017transfer, barreto2017successor, barreto2018transfer}, as well as representations that explicitly decouple dynamics and reward to facilitate transfer \citep{zhang2018decoupling}. More recently, neurosymbolic world models have been used for zero-shot adaptation to new reward functions defined over a shared structured state space \citep{tamassia2026towards}, while WOMBET \citep{kim2026wombet} uses a learned source-task world model to generate experience for subsequent target-task adaptation. These works demonstrate the broader utility of semantically meaningful dynamics models. We investigate complementary capabilities within the TD-MPC setting, asking whether explicit state predictions can support analytic reward evaluation, deployment-time state constraints, and transfer between reward-defined tasks without sacrificing the control performance of latent TD-MPC methods.

\section{Preliminaries}
\paragraph{Continuous control.}
We consider a discounted Markov decision process $\mathcal{M}{=}(\mathcal{S},\mathcal{A},P,r,\gamma)$, where $s_t{\in}\mathcal{S}$ and $a_t{\in}\mathcal{A}$ denote the state and action, $s_{t+1}{\sim} P(\cdot|s_t,a_t)$ is the environment transition, $r_t{=}r(s_t,a_t)$ is the reward, and $\gamma\in(0,1)$ is the discount factor. Transitions are stored in a replay buffer $\mathcal{D}$. We use $Q(s,a)$ to denote an action-value function and $Q^{-}$ its target network; when an ensemble is used, $Q_i$ denotes its $i$\textsuperscript{th} member. $H$ denotes the finite rollout horizon.

\paragraph{TD-MPC and MPPI.}
TD-MPC performs short-horizon MPC using a learned world model together with a terminal value estimate. At each state, MPPI \citep{williams2017model} maintains a factorized Gaussian distribution over an $H$-step action sequence,
\begin{equation}
q_{\mathrm{MPC}}(\mathbf{a}|s)
=
\prod_{j=0}^{H-1}
\mathcal{N}
\left(
a_j;
\mu_j^{\mathrm{MPC}},
\operatorname{diag}\big((\sigma_j^{\mathrm{MPC}})^2\big)
\right),
\end{equation}
where $\mathbf{a}{=}(a_0,\ldots,a_{H-1})$.
Candidate action sequences are evaluated by rolling them out through the learned model using predicted rewards and a terminal critic value. MPPI iteratively updates the search mean $\mu_j^{\mathrm{MPC}}$ and standard deviation $\sigma_j^{\mathrm{MPC}}$, and the first action of the optimized sequence is executed. 

\section{Method}
\begin{wrapfigure}[12]{r}{0.43\linewidth}
  \vspace{-40pt}
  \centering
  \includegraphics[width=\linewidth]{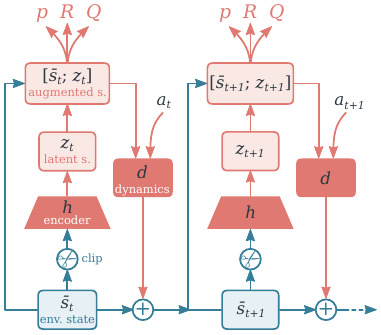}
  \caption{\textbf{S-TD-MPC architecture.}}
  \label{fig:architecture}
\end{wrapfigure}
Our goal is to retain the strong control performance and sample-efficient learning of the TD-MPC2 family while making imagined trajectories explicitly available in the environment state space.
To achieve this, S-TD-MPC replaces recursive latent state prediction with direct propagation of the normalized physical state, augmented by latent features recomputed from each predicted state, as shown in Fig.~\ref{fig:architecture}. We first describe the resulting world model architecture, then present the training objectives for the world model and policy, including MPC-based value targets and selective reanalysis, and finally analyze the resulting value backups and stale-target error.

\subsection{S-TD-MPC World Model Architecture}
\label{sec:architecture}


\paragraph{Components.}
Our world model consists of five learnable components together with a running state normalizer.
Below, $\bar{s}=(s-\mu_s)/\sigma_s$ denotes the normalized environment state, $\tilde{s}=\operatorname{clip}(\bar{s},-c,c)$ is its clipped version used as neural network input, and $z=h(\tilde{s})$ is a learned auxiliary latent feature:
\begin{center}
\begin{tabular}{lll}
\textbf{Encoder} &
$z=h(\tilde{s})$ &
\textcolor{gray}{Extracts nonlinear features from the normalized state} \\

\textbf{State dynamics} &
$\bar{s}'=\bar{s}+d(\bar{s},z,a)$ &
\textcolor{gray}{Predicts the next normalized state} \\

\textbf{Reward} &
$\hat{r}=R(\bar{s},z,a)$ &
\textcolor{gray}{Predicts the reward of a transition} \\

\textbf{Terminal value} &
$\hat{q}=Q(\bar{s},z,a)$ &
\textcolor{gray}{Predicts discounted return} \\

\textbf{Policy prior} &
$\hat{a}\sim p(\bar{s},z)$ &
\textcolor{gray}{Provides an action prior for planning}
\end{tabular}
\end{center}

\paragraph{Design.}
Unlike latent world models such as TD-MPC2, which recursively predict a learned latent state, we directly propagate the normalized environment state $\bar{s}$ through the model.
The learned feature $z$ augments the state rather than replacing it, such that all prediction heads operate on the combined representation $[\tilde{s};z]$.
The dynamics model uses a residual transition, $d(\bar{s},z,a)=\delta_{\max}\tanh(f([\tilde{s};z],a)/\delta_{\max})$, which bounds the predicted state change while retaining an explicit identity path.
Importantly, clipping is used only for neural-network inputs, whereas the recursively propagated state remains unclipped.
This design preserves an explicit physical state-space representation throughout planning, while learned latent features provide additional nonlinear representation capacity.

\subsection{Training Objectives}
\label{sec:training}

\paragraph{Joint model and policy learning.}
We train the world model from trajectory segments sampled from the replay buffer.
Starting from $\hat{\bar{s}}_0=\bar{s}_0$, the dynamics model is recursively unrolled under the recorded action sequence, producing predicted states $\hat{\bar{s}}_{1:H}$ and corresponding latent features $z_t=h(\tilde{s}_t)$. The encoder, dynamics, reward, and value models are jointly optimized with
\begin{equation}
\mathcal{L}_{\mathrm{WM}}
=
\mathbb{E}_{(s,a,r,s')_{0:H}\sim\mathcal{D}}
\left[
\sum_{t=0}^{H-1}
\rho^t
\left(
\lambda_s \mathcal{L}_s^t
+
\lambda_r \mathcal{L}_r^t
+
\lambda_Q \mathcal{L}_Q^t
\right)
\right],
\label{eq:world_model_loss}
\end{equation}
where $\rho\in(0,1]$ downweights temporally distant predictions. The individual objectives are
\begin{equation}
\mathcal{L}_s^t
=
\ell_{\mathrm{Huber}}
\left(
\hat{\bar{s}}_{t+1},
\bar{s}_{t+1}
\right),
\quad
\mathcal{L}_r^t
=
\mathrm{CE}
\left(
\hat r_t,r_t
\right),
\quad
\mathcal{L}_Q^t
=
\frac{1}{N_Q}
\sum_{i=1}^{N_Q}
\mathrm{CE}
\left(
\hat q_t^{\,i},
y_t
\right),
\label{eq:model_component_losses}
\end{equation}
where $\mathrm{CE}$ denotes categorical cross-entropy. Unlike the latent consistency objective used in TD-MPC2, our dynamics model is directly supervised against the observed normalized state, thereby constraining recursive model predictions in the physical state space. Following TD-MPC2 \citep{hansen2024td}, reward and value prediction are formulated as distributional regression: scalar reward and value targets are two-hot encoded and optimized with categorical cross-entropy \citep{bellemare2017distributional}. The planner-based value target $y_t$ is introduced in the following paragraph.

The policy prior is trained separately using the action distribution produced by MPC \citep{wang2025bootstrapped}. Let
$q_{\mathrm{MPC}}(\cdot|s)
=
\mathcal{N}
\left(
\mu_{\mathrm{MPC}},
\operatorname{diag}(\sigma_{\mathrm{MPC}}^2)
\right)$
denote the first-step Gaussian of the final MPPI search distribution, and let
$p_\theta(\cdot|s)
=
\mathcal{N}
\left(
\mu_\theta,
\operatorname{diag}(\sigma_\theta^2)
\right)$
denote the learned policy prior. For states with valid planner targets, we optimize
\begin{equation}
\mathcal{L}_{\pi}
=
\mathbb{E}_{s\sim\mathcal{D}}
\left[
\lambda_{\mathrm{KL}}
\frac{
D_{\mathrm{KL}}
\left(
p_\theta(\cdot|s)
\,\|\,q_{\mathrm{MPC}}(\cdot|s)
\right)
}{
S_{\mathrm{KL}}
}
-
\lambda_{\mathcal H}
\mathcal{H}
\left(
p_\theta(\cdot|s)
\right)
\right],
\label{eq:policy_loss}
\end{equation}
where $D_{\mathrm{KL}}$ denotes KL divergence, $\mathcal{H}$ denotes entropy, 
and $S_{\mathrm{KL}}$ is an online running scale of the KL objective used to stabilize optimization. Rather than imitating only the selected MPC action, this objective distills the full search distribution, allowing the policy prior to capture both the preferred action and the uncertainty of the planner.

\paragraph{MPC-based value targets.}
A key distinction lies in how the value target $y_t$ is constructed. In TD-MPC2, the critic is bootstrapped using actions sampled from the learned policy prior,
\begin{equation}
y_t^{\pi}
=
r_t
+
\gamma
Q^{-}
\left(
\bar{s}_{t+1},
a_{t+1}^{\pi}
\right),
\qquad
a_{t+1}^{\pi}
\sim
p_\theta(\cdot|\bar{s}_{t+1}),
\label{eq:policy_td_target}
\end{equation}
where $Q^{-}$ denotes the target critic. However, the resulting value estimates are subsequently used to bootstrap MPC, creating a planner--value mismatch when MPC and the policy favor different actions. BMPC reduces this gap by training the policy to imitate the MPC expert \citep{wang2025bootstrapped}, while BOOM introduces an explicit behavior-alignment objective between the policy and planner \citep{zhan2026bootstrap}. TD-M(PC)$^2$ likewise reduces the discrepancy by regularizing the learned policy toward replay behavior \citep{lin2025td} that is more consistent with planner-induced actions. These approaches mitigate the MPC--policy mismatch by bringing the policy closer to planner behavior. We instead additionally address this mismatch at the value-learning level by defining the Bellman continuation directly using actions produced by MPC.

More generally, we introduce a $k$-step planner backup, where $k$ controls how far the cached MPC trajectory is rolled out before value bootstrapping. Let $\{a_j^{\mathrm{MPC}},\sigma_j^{\mathrm{MPC}}\}_{j=0}^{H-1}$ denote the cached MPC solution starting from $\bar{s}_{t+1}$, and let $\hat{\bar{s}}^{(j)}$ denote the state obtained after $j$ model transitions along this action sequence, with $\hat{\bar{s}}^{(0)}=\bar{s}_{t+1}$. For $0\leq k<H$, the target is
\begin{equation}
y_t
=
r_t
+
\gamma
\left[
\sum_{j=0}^{k-1}
\gamma^j
R
\left(
\hat{\bar{s}}^{(j)},
z^{(j)},
a_j^{\mathrm{MPC}}
\right)
+
\gamma^k
\min_{i\in\mathcal{I}}
Q_i^{-}
\left(
\hat{\bar{s}}^{(k)},
z^{(k)},
\tilde{a}_k^{\mathrm{MPC}}
\right)
\right],
\label{eq:mpc_td_target}
\end{equation}
where $\mathcal{I}$ indexes the five target critics used in our experiments and
\begin{equation}
\tilde{a}_k^{\mathrm{MPC}}
=
a_k^{\mathrm{MPC}}
+
\eta\,
\sigma_k^{\mathrm{MPC}}
\odot
\epsilon,
\qquad
\epsilon\sim\mathcal{N}(0,I),
\label{eq:mpc_target_action}
\end{equation}
introduces local action perturbations according to the final MPPI search variance. 
For $k=H$, the terminal estimate follows the terminal bootstrap used by the planner. The special case $k=0$ requires no imagined rollout and directly replaces the policy action in the one-step TD target with the current MPC action. Increasing $k$ progressively incorporates model-predicted rewards along the MPC trajectory. Thus, $k$ explicitly controls the trade-off between a purely value-based planner target and a longer model-based planner backup.

\paragraph{Reanalysis via Bellman Target Bounds.}
Planner targets stored in the replay buffer are generated by earlier versions of the world model and critic and therefore become increasingly stale as training progresses. Reanalysis addresses this issue by rerunning MPC on replay states to refresh outdated planner targets, as adopted in BMPC \citep{wang2025bootstrapped} and more recent TD-MPC variants such as EfficientTDMPC \citep{evers2026efficienttdmpc}. However, reanalyzing all sampled transitions is computationally expensive and ignores that stale planner targets can have substantially different effects on value learning. We therefore perform budgeted reanalysis and selectively refresh transitions according to their estimated influence on the Bellman target.

For a replay transition $i$, let $A_i$ denote the age of its cached planner target and define
\begin{equation}
g_i
=
\left\|
\nabla_a
Q^{-}
\left(
\bar{s}'_i,
a
\right)
\big|_{a=a_i^{\mathrm{MPC}}}
\right\|_2,
\label{eq:q_action_sensitivity}
\end{equation}
which measures the local action sensitivity of the target critic around the cached MPC action. We assign each planner target the priority
\begin{equation}
S_i
=
A_i^2
+
\beta A_i g_i,
\label{eq:reanalyze_priority}
\end{equation}
where the first term prioritizes older planner targets, while the second emphasizes stale targets whose value estimates are more sensitive to changes in the planner action. As shown in the following section, this form is motivated by an upper bound on the Bellman-target error induced by stale
planner actions.

At each reanalysis event, a fixed computation budget is allocated to the transitions with the largest priorities $S_i$. MPC is rerun in parallel on the selected replay states using the current world model and critic, and the corresponding cached action sequences, search means, search standard deviations, and planner versions are replaced by the newly computed solutions. The refreshed planner targets are then immediately used for value and policy learning. For a fair comparison with BMPC \citep{wang2025bootstrapped}, we use the same reanalysis schedule, performing reanalysis every 10 network updates and refreshing 20 replay transitions per event, with a network-update batch size of 256.

\subsection{Theoretical Analysis}
\label{sec:theory}

\paragraph{MPC-Based Value Backup Analysis.} We first characterize the mismatch induced by using a policy-trained critic to bootstrap MPC. Consider the one-step continuation terms
$\mathcal{T}_{\pi}Q=r+\gamma Q(s',a^\pi)$ and
$\mathcal{T}_{\mathrm{MPC}}Q=r+\gamma Q(s',a^{\mathrm{MPC}})$.
If $Q(s',\cdot)$ is $L_Q$-Lipschitz in action, then
\[
\left|
\mathcal{T}_{\mathrm{MPC}}Q-\mathcal{T}_{\pi}Q
\right|
\le
\gamma L_Q
\left\|
a^{\mathrm{MPC}}-a^\pi
\right\|.
\]
Thus, the discrepancy between the value target used for critic learning and the continuation actually preferred by MPC grows directly with the MPC--policy action mismatch. Our MPC-based target removes this source of mismatch by evaluating the critic on MPC actions.

We next study the effect of the MPC-backup depth $k$. For the analysis, we fix the learned model and policy prior and consider an exact $H$-step MPC optimizer; finite-sample MPPI is an approximation of this idealized operator.
Let $\mathcal{J}_k(Q;x,\xi)$ denote the $k$-step continuation return evaluated along MPC action sequence $\xi$, where $x=(\bar{s},z)$, and let $\Psi_H(Q;x)$ denote the solution of the $H$-step MPC problem. The induced MPC-based Bellman operator is
\begin{equation}
(\mathcal{T}_{k|H}Q)(x,a)
=
r(x,a)
+
\gamma\,
\mathbb{E}_{x'}
\left[
\mathcal{J}_k
\left(
Q;x',
\Phi_k\Psi_H(Q;x')
\right)
\right],
\label{eq:planner_bellman_operator}
\end{equation}
where $\Phi_k$ extracts the MPC actions required by the $k$-step backup, including its bootstrap action. The $k=H$ case recovers the standard multi-step Bellman contraction \citep{efroni2018beyond, efroni2019combine}, while we additionally characterize the truncated case $k<H$.

\begin{theorem}[Contractivity of MPC-Based Value Backups]
\label{thm:planner_contraction}
Assume $\gamma\in(0,1)$, a fixed learned model and policy prior, and that the terminal value operator is non-expansive in $Q$ under the supremum norm.
If the full-horizon MPC exactly optimizes the same return used by the $H$-step target, then
\begin{equation}
\left\|
\mathcal{T}_{H|H}Q
-
\mathcal{T}_{H|H}Q'
\right\|_\infty
\le
\gamma^{H+1}
\left\|
Q-Q'
\right\|_\infty .
\label{eq:full_horizon_contraction}
\end{equation}
For $k<H$, suppose the extracted MPC solution is $L_{\Psi,k}$-Lipschitz in $Q$, and $\mathcal{J}_k$ is $L_{J,k}$-Lipschitz in the MPC solution. Then
\begin{equation}
\left\|
\mathcal{T}_{k|H}Q
-
\mathcal{T}_{k|H}Q'
\right\|_\infty
\le
\left(
\gamma^{k+1}
+
\gamma L_{J,k}L_{\Psi,k}
\right)
\left\|
Q-Q'
\right\|_\infty .
\label{eq:truncated_horizon_bound}
\end{equation}
Hence the truncated backup is contractive whenever
$\gamma^{k+1}+\gamma L_{J,k}L_{\Psi,k}<1$.
\end{theorem}

\begin{proof}
See Appendix~\ref{app:proof_contraction}.
\end{proof}

The theorem reveals two regimes. When $k=H$, MPC trajectory selection and value evaluation are fully matched, recovering the standard $\gamma^{H+1}$ contraction. For $k<H$, the truncated backup introduces an additional sensitivity term $\gamma L_{J,k}L_{\Psi,k}$. Although the full-horizon backup has the cleanest contraction guarantee, it relies on a longer learned-model rollout and is therefore more exposed to model error. In practice, we adopt $k=0$, which provides the most stable empirical performance.

\paragraph{Bellman Target Error from Stale MPC Actions.}
We now specialize to the practical case $k=0$. Let $a_i^{\mathrm{cached}}$ denote the MPC action stored in the replay buffer, and let $a_i^{\mathrm{current}}$ denote the action obtained by rerunning the current MPC at $\bar{s}'_i$. We define the Bellman-target error induced by the cached MPC action as
\begin{equation}
\mathcal{E}^{\mathrm{BT}}_i
=
\Big|
\left[
r_i+\gamma Q^{-}
\left(
\bar{s}'_i,a_i^{\mathrm{cached}}
\right)
\right]
-
\left[
r_i+\gamma Q^{-}
\left(
\bar{s}'_i,a_i^{\mathrm{current}}
\right)
\right]
\Big|,
\label{eq:bellman_target_error}
\end{equation}
which measures the discrepancy between the target computed using the cached MPC action and the target obtained by replanning with the current MPC.

\begin{theorem}[Bellman Target Error Bound under Stale MPC Actions]
\label{thm:stale_mpc_target}
Assume that, at $\bar{s}'_i$, the $\ell_2$ change in the MPC action is at most $\rho_i$ per planner update, and that $Q^{-}(\bar{s}'_i,\cdot)$ has an $L_i$-Lipschitz gradient with respect to the action. Then
\begin{equation}
\mathcal{E}^{\mathrm{BT}}_i
\le
\gamma
\left(
\rho_i A_i g_i
+
\frac{L_i\rho_i^2}{2}A_i^2
\right).
\label{eq:stale_mpc_target_bound}
\end{equation}
\end{theorem}

\begin{proof}
See Appendix~\ref{app:proof_stale_mpc}.
\end{proof}

The bound shows that the Bellman-target error induced by a stale MPC action grows with both the target age $A_i$ and the local action sensitivity $g_i$ of the critic. Treating the unknown local constants $\rho_i$ and $L_i$ as approximately shared within a reanalysis batch, removing common positive factors, and absorbing the remaining relative weighting into $\beta$ motivates the priority in \Eqref{eq:reanalyze_priority}.

\section{Experiments}

\subsection{Experimental Setup}

\paragraph{Baselines.}
We compare S-TD-MPC against four strong continuous-control baselines: (1) TD-MPC2 \citep{hansen2024td} learns task-oriented latent dynamics and performs short-horizon MPC with learned reward and value models. (2) BMPC \citep{wang2025bootstrapped} trains the policy to imitate an MPC expert and uses the learned policy to improve subsequent planning. (3) BOOM \citep{zhan2026bootstrap} further couples policy learning and online planning through explicit behavior alignment. (4) MRS.Q \citep{chang2026surprising} combines a learned latent world model with short-horizon MPPI search and serves as a strong recent search-based baseline.

\paragraph{Benchmarks and Implementation.}
We evaluate S-TD-MPC on 7 challenging high-dimensional tasks from the DMC (DeepMind Control)~\citep{tassa2018deepmind}, covering the Humanoid and Dog domains. We use a single S-TD-MPC configuration across all tasks; detailed implementation settings, baseline sources, computational setup, and hyperparameters are provided in Appendix~\ref{app:implementation_details}.

\subsection{Experimental Results}
\label{sec:experimental_results}
\begin{figure}[h]
    \centering
    \includegraphics[width=\linewidth]{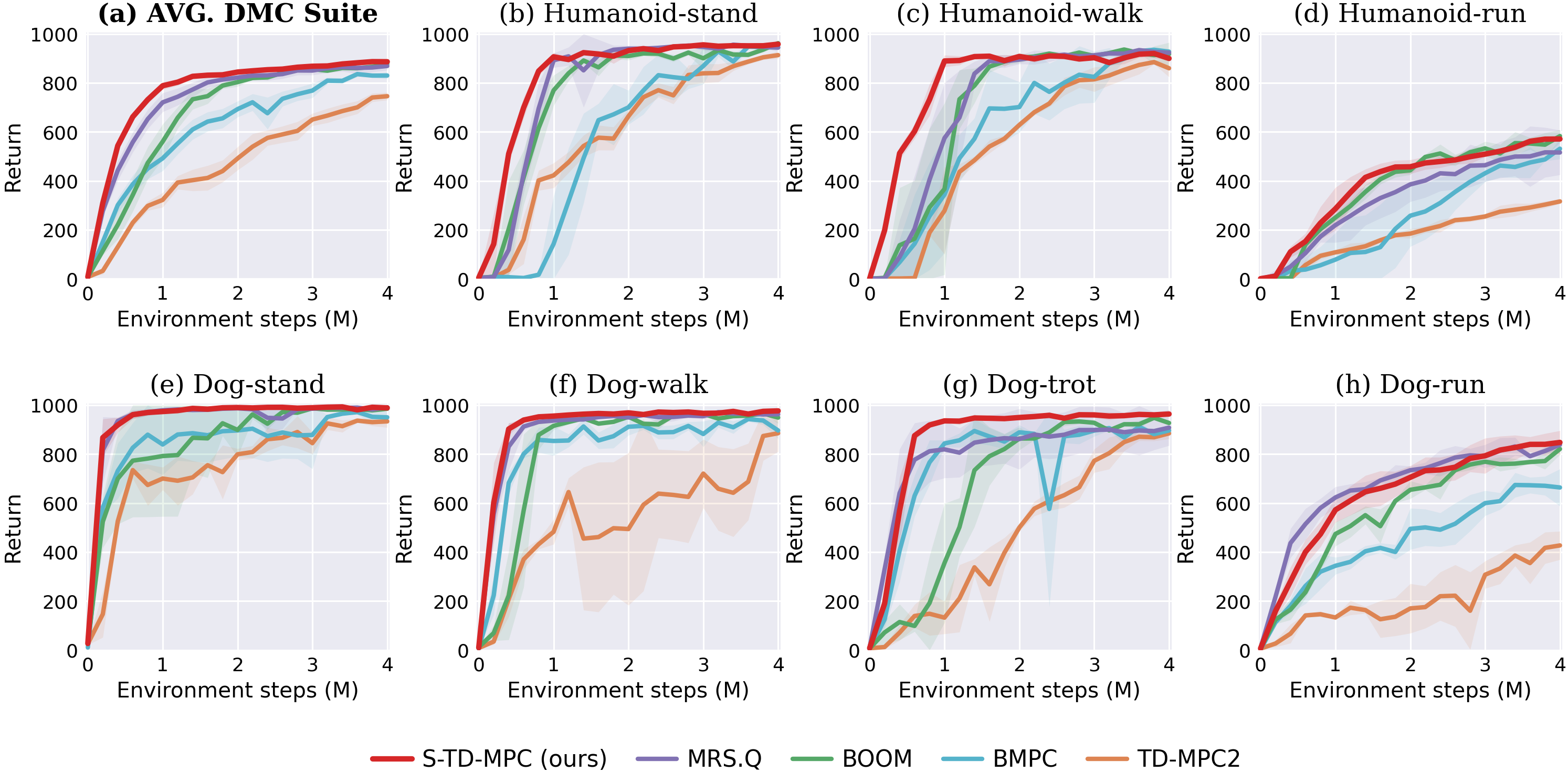}
    \vspace{-0.6cm}
    \caption{ \textbf{Training curves.} Solid lines denote mean episodic returns across three seeds, while shaded regions show ±1 standard deviation. The AVG. DMC Suite curve averages the seven task-wise curves.}
    \vspace{-0.2cm}
    \label{fig:all_methods_dmc}
\end{figure}

\paragraph{Overall performance.}
Figure~\ref{fig:all_methods_dmc} and Table~\ref{tab:dmc_main_results} compare S-TD-MPC with the four baselines on seven challenging DMC Suite tasks. S-TD-MPC achieves the highest overall average return of $886.9$, compared with $867.7$ for BOOM, $864.2$ for MRS.Q, $831.8$ for BMPC, and $728.6$ for TD-MPC2. It obtains the best final performance on six of the seven tasks, with Humanoid-Walk being the only exception. In particular, S-TD-MPC reaches $571.9$ on Humanoid-Run and $845.3$ on Dog-Run, the two most challenging tasks in our benchmark, while also maintaining near-saturated performance on the remaining Dog and Humanoid tasks. These results show that explicitly propagating the physical state, while retaining learned latent features for additional representation capacity, does not require sacrificing the strong control performance of latent TD-MPC methods.

\paragraph{Learning performance.}
The learning curves in Figure~\ref{fig:all_methods_dmc} further show that S-TD-MPC remains competitive throughout training rather than improving only at convergence. The average return rises rapidly and remains above the baselines for most of training. On Humanoid-Stand, Humanoid-Walk, Dog-Stand, Dog-Walk, and Dog-Trot, S-TD-MPC reaches high returns within roughly the first million environment steps, while on the more difficult Humanoid-Run and Dog-Run tasks it continues to improve steadily throughout training and attains the highest final return. Overall, these results indicate that maintaining explicit physical-state predictions preserves both final performance and sample efficiency on challenging high-dimensional continuous-control tasks.

\begin{table}[h]
\centering
\caption{
Total average return on 7 challenging DMC Suite tasks at 4M environment steps.
Each entry reports the mean $\pm$ std across three independent seeds, where the score for each seed is averaged over its final three evaluation points. Higher is better.
}
\label{tab:dmc_main_results}

\setlength{\tabcolsep}{5.0pt}
\renewcommand{\arraystretch}{1.15}

\resizebox{\textwidth}{!}{
\begin{tabular}{l|ccccccc|c}
\toprule
\textbf{DMC Suite}
& H-Stand
& H-Walk
& H-Run
& D-Stand
& D-Walk
& D-Trot
& D-Run
& \textbf{Average} \\
\midrule

TD-MPC2
& 901.5 {\color{gray}\scriptsize $\pm$ 11.8}
& 872.5 {\color{gray}\scriptsize $\pm$ 27.1}
& 303.5 {\color{gray}\scriptsize $\pm$ 13.2}
& 933.3 {\color{gray}\scriptsize $\pm$ 15.8}
& 815.3 {\color{gray}\scriptsize $\pm$ 110.3}
& 874.5 {\color{gray}\scriptsize $\pm$ 17.7}
& 399.7 {\color{gray}\scriptsize $\pm$ 69.0}
& 728.6 {\color{gray}\scriptsize $\pm$ 19.5}
\\

BMPC
& \cellcolor{secondbest}
  946.0 {\color{gray}\scriptsize $\pm$ 5.6}
& \cellcolor{bestbg}
  \textbf{930.7} {\color{gray}\scriptsize $\pm$ 4.1}
& 497.9 {\color{gray}\scriptsize $\pm$ 37.0}
& 957.7 {\color{gray}\scriptsize $\pm$ 20.1}
& 925.2 {\color{gray}\scriptsize $\pm$ 20.3}
& 896.2 {\color{gray}\scriptsize $\pm$ 12.7}
& 668.8 {\color{gray}\scriptsize $\pm$ 49.0}
& 831.8 {\color{gray}\scriptsize $\pm$ 9.9}
\\

BOOM
& 937.4 {\color{gray}\scriptsize $\pm$ 9.2}
& 917.6 {\color{gray}\scriptsize $\pm$ 28.0}
& \cellcolor{secondbest}
  561.0 {\color{gray}\scriptsize $\pm$ 32.9}
& 982.2 {\color{gray}\scriptsize $\pm$ 6.0}
& 956.9 {\color{gray}\scriptsize $\pm$ 9.7}
& \cellcolor{secondbest}
  932.1 {\color{gray}\scriptsize $\pm$ 9.3}
& 786.6 {\color{gray}\scriptsize $\pm$ 20.0}
& \cellcolor{secondbest}
  867.7 {\color{gray}\scriptsize $\pm$ 7.2}
\\

MRS.Q
& 942.9 {\color{gray}\scriptsize $\pm$ 16.9}
& \cellcolor{secondbest}
  928.9 {\color{gray}\scriptsize $\pm$ 10.8}
& 516.9 {\color{gray}\scriptsize $\pm$ 96.5}
& \cellcolor{secondbest}
  986.9 {\color{gray}\scriptsize $\pm$ 5.9}
& \cellcolor{secondbest}
  962.7 {\color{gray}\scriptsize $\pm$ 7.9}
& 904.5 {\color{gray}\scriptsize $\pm$ 70.8}
& \cellcolor{secondbest}
  835.8 {\color{gray}\scriptsize $\pm$ 23.5}
& 864.2 {\color{gray}\scriptsize $\pm$ 19.5}
\\

\textbf{S-TD-MPC}
& \cellcolor{bestbg}
  \textbf{956.0} {\color{gray}\scriptsize $\pm$ 5.5}
& 911.7 {\color{gray}\scriptsize $\pm$ 13.4}
& \cellcolor{bestbg}
  \textbf{571.9} {\color{gray}\scriptsize $\pm$ 9.9}
& \cellcolor{bestbg}
  \textbf{988.1} {\color{gray}\scriptsize $\pm$ 6.9}
& \cellcolor{bestbg}
  \textbf{974.5} {\color{gray}\scriptsize $\pm$ 5.5}
& \cellcolor{bestbg}
  \textbf{961.0} {\color{gray}\scriptsize $\pm$ 8.9}
& \cellcolor{bestbg}
  \textbf{845.3} {\color{gray}\scriptsize $\pm$ 45.8}
& \cellcolor{bestbg}
  \textbf{886.9} {\color{gray}\scriptsize $\pm$ 7.2}
\\

\bottomrule
\end{tabular}
}

\vspace{2pt}
\begin{minipage}{\textwidth}
\footnotesize
\textbf{Task Abbreviation:}
\textbf{H-} denotes the DMC \textit{Humanoid} domain (e.g., H-Stand is Humanoid-Stand);
\textbf{D-} denotes the DMC \textit{Dog} domain (e.g., D-Trot is Dog-Trot). \colorbox{bestbg}{\textbf{Bold}} = best,
\colorbox{secondbest}{Light Shade} = second best. 
\end{minipage}
\vspace{-0.6cm}
\end{table}

\subsection{Ablation Study}


We ablate two key training design choices of S-TD-MPC on Dog-Run and Humanoid-Run, compare S-TD-MPC against its latent-decoder variant on four Dog tasks\rev{, and further investigate the contributions of auxiliary latent features and training objectives on four Humanoid and Dog tasks.}

\begin{figure}[h]
    \centering
    \begin{subfigure}[t]{0.49\linewidth}
        \centering
        \includegraphics[width=\linewidth]{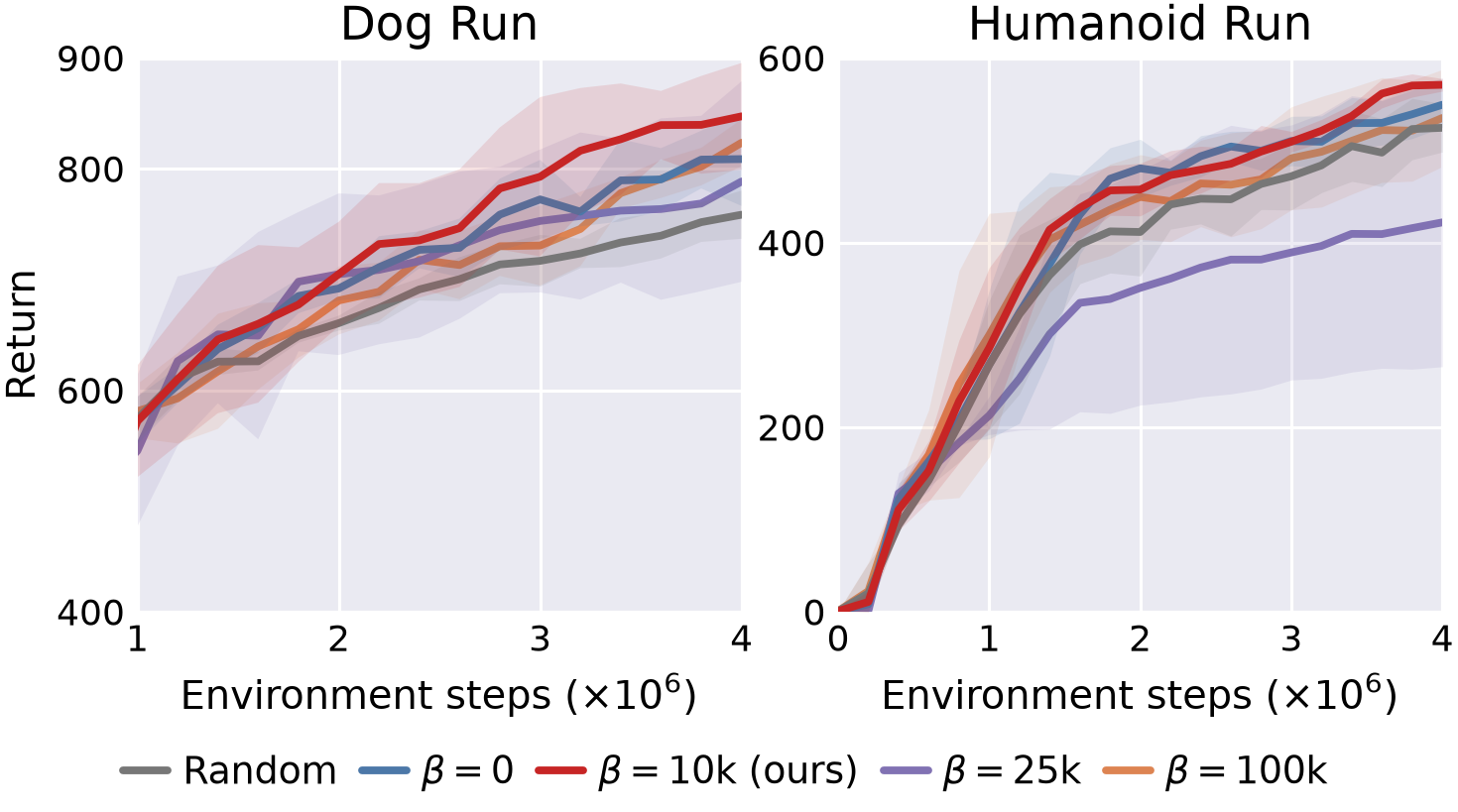}
        \caption{Ablation on reanalysis weight $\beta$.}
        \label{fig:ablation_beta}
    \end{subfigure}
    \hfill
    \begin{subfigure}[t]{0.49\linewidth}
        \centering
        \includegraphics[width=\linewidth]{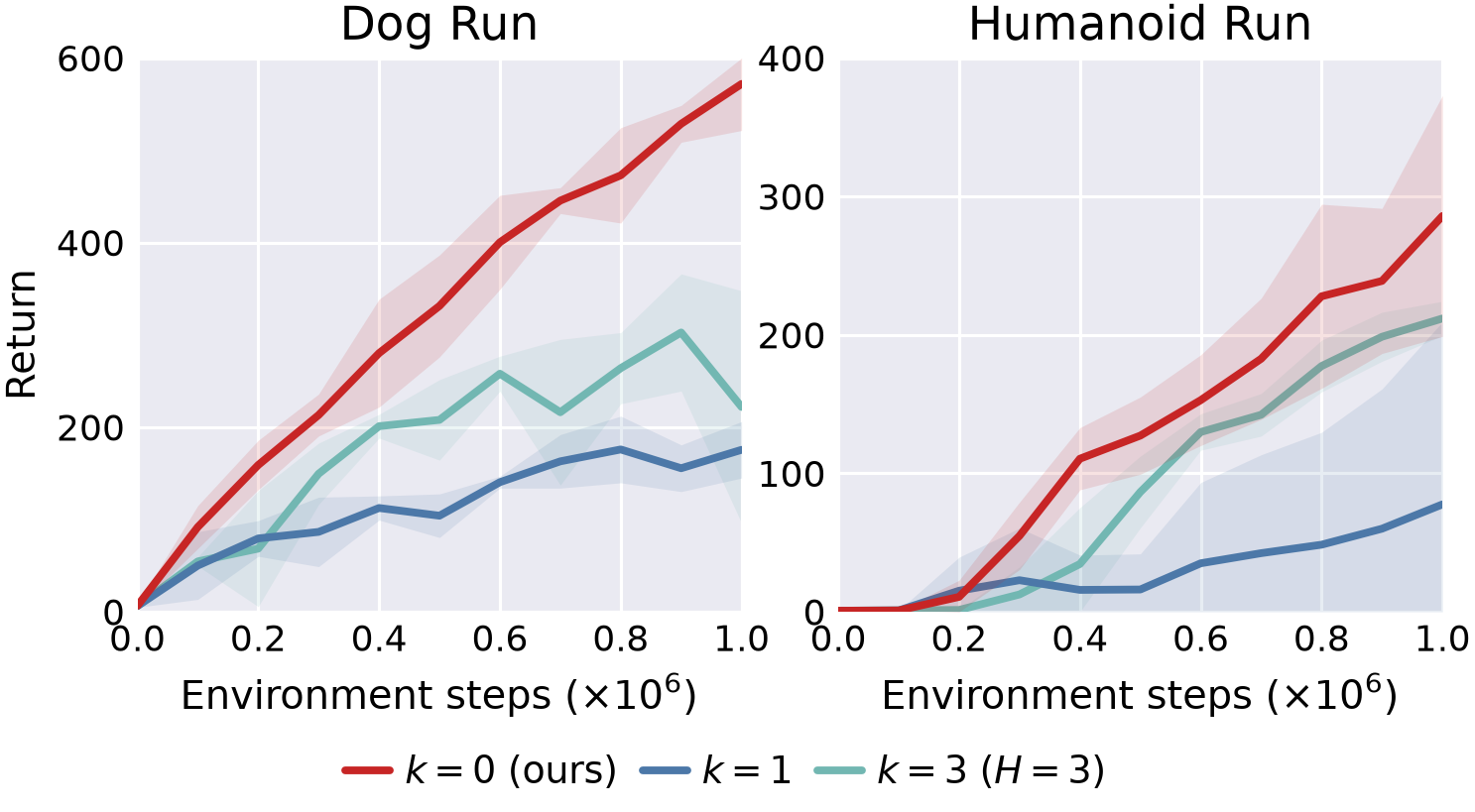}
        \caption{Ablation on MPC backup depth $k$.}
        \label{fig:ablation_k}
    \end{subfigure}
    \vspace{-0.1cm}
    \caption{\textbf{Ablation studies curves.}
    Solid lines show mean return over three seeds; shaded regions indicate $\pm1$ std.}
    \label{fig:ablation_dog_humanoid}
    \vspace{-0.3cm}
\end{figure}

\paragraph{Reanalysis priority.}
Figure~\ref{fig:ablation_beta} studies the sensitivity weight $\beta$ in the reanalysis priority defined in \Eqref{eq:reanalyze_priority}.
We compare our default setting $\beta=10\mathrm{K}$ against age-only prioritization ($\beta=0$), larger sensitivity weights, and random reanalysis as used in BMPC \citep{wang2025bootstrapped}, under the same reanalysis budget.
In both tasks, incorporating critic action sensitivity improves over using target age alone or selecting samples randomly.
A moderate weight of $\beta=10\mathrm{K}$ provides the most consistent performance, whereas excessively large values increasingly emphasize local critic sensitivity and can degrade learning.
These results support using both target age and value sensitivity when allocating the limited reanalysis budget.

\paragraph{MPC backup depth.}
Figure~\ref{fig:ablation_k} compares planner-backup depths $k\in\{0,1,3\}$, where $H=3$.
The one-step MPC-action target ($k=0$) substantially outperforms the longer model-based backups on both Dog-Run and Humanoid-Run.
While increasing $k$ incorporates more rewards along the planned trajectory, it also relies on increasingly long recursive model predictions, making the target more susceptible to model error.
This empirical result is consistent with the trade-off discussed in Section~\ref{sec:theory}: although longer backups can provide a stronger contraction guarantee, the additional imagined rollout can introduce model error.
We therefore use $k=0$ in all main experiments.

\paragraph{Latent-decoder variant comparison.}
We further compare S-TD-MPC with a latent-decoder variant that recursively propagates latent states and reconstructs the physical state through an auxiliary decoder. Relative to S-TD-MPC, the latent-decoder baseline reduces the average return across the four Dog tasks by $22.4\%$ ($943.8\pm11.5$ vs.\ $732.8\pm43.2$), with larger degradation on Dog-Trot ($28.3\%$) and Dog-Run ($57.6\%$). This degradation becomes more pronounced on dynamic tasks, supporting our design choice of directly propagating the physical state rather than reconstructing it from latent rollouts. Full training curves and implementation details are provided in Appendix~\ref{app:latent_decoder_baseline}.

\paragraph{Architecture and training objectives.}
\rev{We further investigate the contributions of the auxiliary latent features and the overall training objectives through three additional ablations on four Humanoid and Dog tasks.
\textit{No-Z Dynamics} removes $z$ only from the dynamics model while retaining it in the reward, value, and policy networks.
\textit{State-Only} removes the auxiliary latent branch entirely, using only the physical state as input to all networks, with a parameter count differing by less than 0.1\% from S-TD-MPC.
\textit{Original Objectives} retains the S-TD-MPC architecture but uses the original TD-MPC2 value and policy objectives.
Further implementation details of the three ablations are provided in Appendix~\ref{app:architecture_ablation}.}

\begin{figure}[t]
    \centering
    \revfigbox{%
        \centering
        \includegraphics[width=\linewidth]{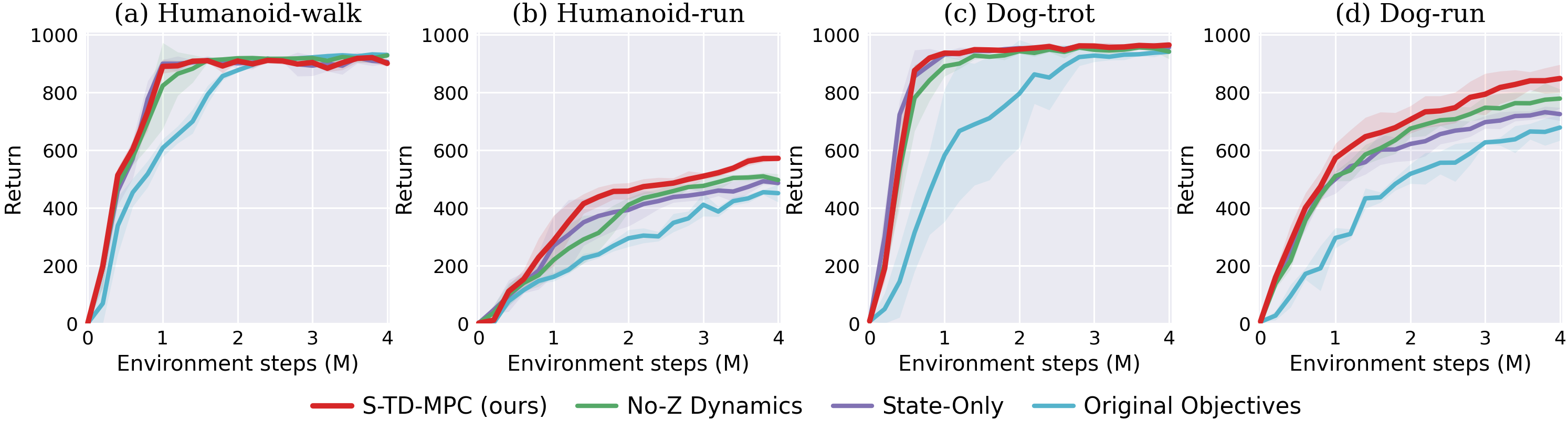}
        \vspace{-0.6cm}
        \caption{\rev{\textbf{Ablation of auxiliary latent features and overall training objectives.}
        Learning curves on four DMC tasks. Solid lines show mean episodic return,
        and shaded regions indicate $\pm1$ standard deviation across seeds.}}
        \label{fig:ablation_architecture_objectives}
    }
    \vspace{-0.4cm}
\end{figure}

\rev{Figure~\ref{fig:ablation_architecture_objectives} shows that removing $z$ from the dynamics model reduces performance on Humanoid-Run and Dog-Run, while the differences on Humanoid-Walk and Dog-Trot are relatively small.
Although the latent feature $z$ introduces no additional information beyond the physical state, it provides a shared nonlinear representation learned jointly with the dynamics, reward, value, and policy networks.
This may offer a useful inductive bias for learning complex state transitions.
Removing the latent branch entirely further reduces performance on Dog-Run, suggesting that the learned features also benefit other prediction heads.
Finally, using the original TD-MPC2 objectives leads to lower returns on both running tasks, highlighting the contribution of our training objectives.
Overall, these results suggest that both auxiliary latent features and the combined training objectives improve control performance, particularly on challenging running tasks.}

\subsection{Downstream Capabilities}
Explicit physical-state rollouts make quantities defined in physical coordinates directly accessible to the planner. We highlight zero-shot task transfer and deployment-time state constraints in the main text, while analytic reward evaluation is provided in Appendix~\ref{app:Analytic Reward Evaluation}. Detailed setups and implementation details are provided in Appendix~\ref{app:downstream}.

\begin{figure}[h]
    \centering
    \revfigbox{%
        \centering
        \includegraphics[width=\linewidth]{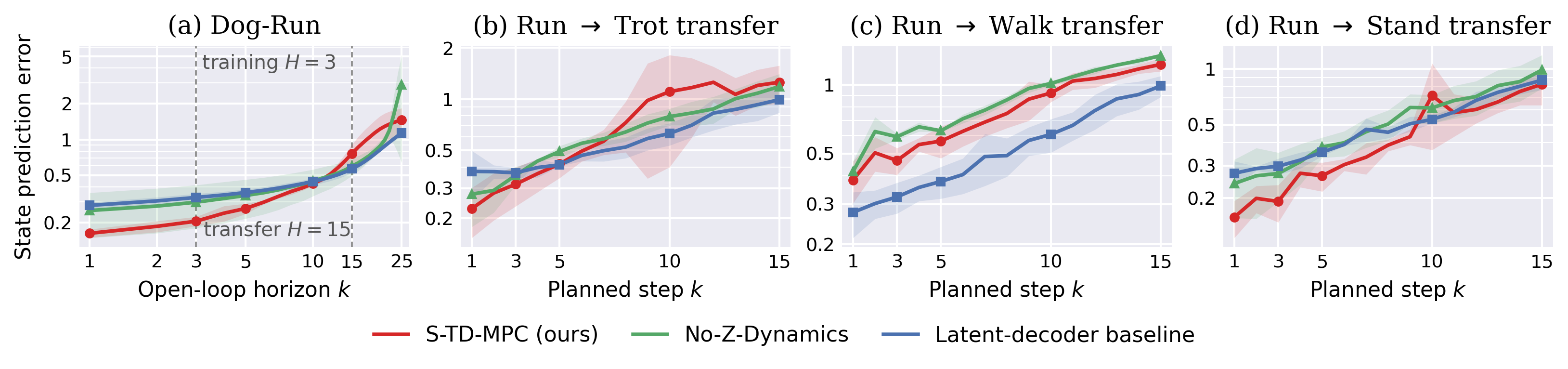}
        \vspace{-0.6cm}
        \caption{\rev{\textbf{Multi-step physical-state prediction error.} (a) Open-loop prediction error on Dog-Run using each model's own MPC trajectories. (b)--(d) Prediction errors of 15-step action sequences selected during zero-shot transfer. Solid lines show mean normalized RMSE, and shaded regions indicate $\pm1$ standard deviation across three seeds.}}
        \label{fig:main_prediction_error}
    }
    \vspace{-0.2cm}
\end{figure}

\paragraph{Multi-step physical-state prediction.}
\rev{We evaluate the accuracy of recursive physical-state predictions for S-TD-MPC, No-Z Dynamics, and the latent-decoder baseline over different rollout horizons.
All models are initialized from real physical states and recursively predict future states using recorded action sequences without intermediate ground-truth corrections.
Figure~\ref{fig:main_prediction_error} shows that S-TD-MPC achieves lower short-horizon prediction error on Dog-Run when each model is evaluated on trajectories generated by its own MPC controller, particularly within the training horizon $H=3$.
However, this advantage does not consistently extend to longer horizons, and the relative prediction accuracy varies across the three zero-shot transfer tasks.
These results demonstrate the short-horizon prediction accuracy of S-TD-MPC while also revealing the limitations of long open-loop rollouts.
Additional results on Humanoid-Run, paired trajectory comparisons, and experimental details are provided in Appendix~\ref{app:state_prediction_error}.}

\paragraph{Zero-shot task transfer.}
A central advantage of explicit state prediction is that the learned dynamics can be reused when the physical system remains unchanged but the task objective changes. We train S-TD-MPC on each of Dog-Run, Dog-Trot, Dog-Walk, and Dog-Stand, then freeze the learned model and replace the planning reward with the analytic reward of a target task. Because the source-task critic is no longer valid after the objective changes, we remove the terminal $Q$ bootstrap and increase the planning horizon from $H=3$ to $H=15$.

Table~\ref{tab:main_transfer} shows all source--target combinations, with the off-diagonal entries corresponding to the 12 directed zero-shot transfers. S-TD-MPC transfers effectively across objectives, particularly when the target behavior is close to that encountered during source-task training. 
\begin{wraptable}[12]{r}{0.38\linewidth}
  \vspace{-0pt}
  \centering
  \caption{Zero-shot task transfer with S-TD-MPC.}
  \label{tab:main_transfer}
  \small
  \setlength{\tabcolsep}{3.5pt}
  \renewcommand{\arraystretch}{1.05}
  \begin{tabular}{lcccc}
    \toprule
    & \multicolumn{4}{c}{Target} \\
    \cmidrule(lr){2-5}
    Source & Run & Trot & Walk & Stand \\
    \midrule
    Run   & \origcell{891.5} & 911.2 & 676.2 & 942.2 \\
    Trot  & 471.2 & \origcell{972.2} & 910.2 & 982.4 \\
    Walk  & 324.9 & 626.8 & \origcell{985.2} & 989.2 \\
    Stand & 274.1 & 432.5 & 880.8 & \origcell{999.0} \\
    \bottomrule
  \end{tabular}
  \vspace{-8pt}
\end{wraptable}
Moreover, transfer is notably asymmetric: a model trained on Dog-Run transfers well to Trot, Walk, and Stand, whereas Dog-Stand transfers poorly to the more dynamic locomotion tasks. 
This is consistent with running exposing the dynamics model to a broader range of joint configurations, velocities, contacts, and actions, while standing occupies a narrower region of the state-action space. 
Compared with a latent-decoder baseline introduced in Appendix~\ref{app:latent_decoder_baseline}, S-TD-MPC achieves higher return on 10 of the 12 transfer directions, with an average off-diagonal return of 701.8 versus 533.9. Full baseline results, implementation details, and further analysis are provided in Appendix~\ref{app:Zero-Shot Task Transfer}.

\begin{figure}[h]
    \centering
    \includegraphics[width=\linewidth]{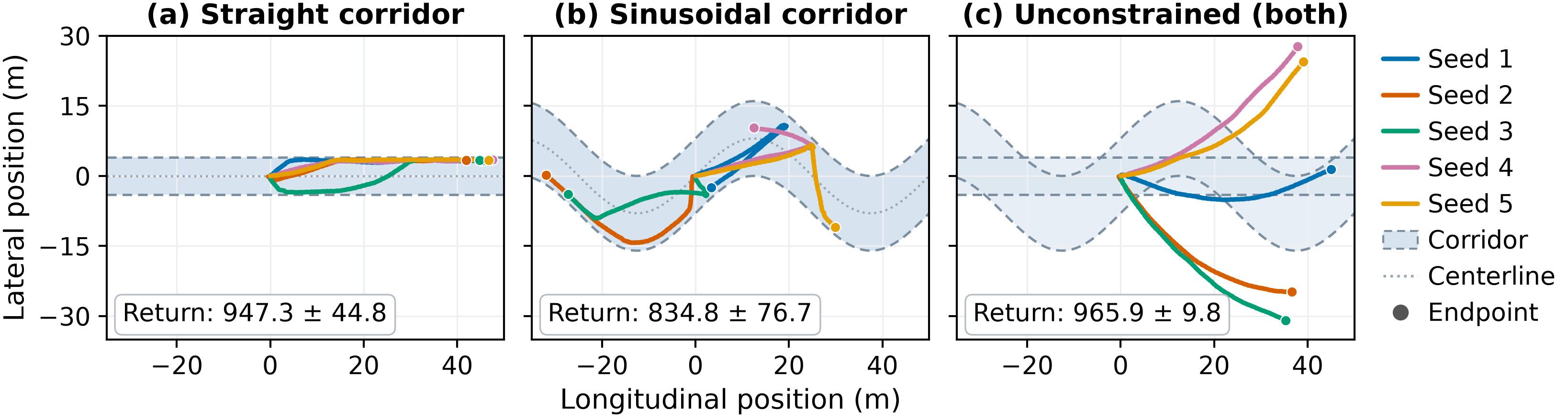}
    \vspace{-0.6cm}
    \caption{\textbf{Deployment-time spatial constraints on Dog-Trot.}}
    \vspace{-0.2cm}
    \label{fig:main_corridor_trajectories}
\end{figure}

\paragraph{Deployment-time state constraints.}
Explicit state predictions also allow physical constraints to be introduced directly into MPC without retraining the learned dynamics. We first impose spatial constraints on Dog-Trot by penalizing predicted trajectories that leave a prescribed corridor. Figure~\ref{fig:main_corridor_trajectories} shows that S-TD-MPC can follow both straight and sinusoidal feasible regions while maintaining strong locomotion performance: the constrained controller achieves $947.3\pm44.8$ in the straight corridor and $834.8\pm76.7$ in the sinusoidal corridor, compared with $965.9\pm9.8$ for unconstrained Dog-Trot. 
We further evaluate joint-space constraints on Dog-Run, where target configurations are imposed on either the back-left leg or the neck. 
These experiments show that constraint difficulty depends strongly on the task relevance of the constrained state: modifying the neck preserves substantially more running performance than constraining the locomotion-critical leg joints. 
Full state-constraint experiments, baseline comparisons, further analysis, and implementation details are provided in Appendix~\ref{app:Deployment-Time State Constraints}.

\section{Conclusion}
We introduced S-TD-MPC, a world model for continuous control that directly propagates the physical state while augmenting it with learned latent features. This preserves physical semantics in imagined trajectories without sacrificing the strong performance of modern TD-MPC methods. We further align value learning with planning through MPC-based Bellman targets and selective reanalysis. Across challenging DMC tasks, S-TD-MPC achieves strong control performance while enabling capabilities not directly available from purely latent rollouts: zero-shot transfer across reward-defined tasks, deployment-time state constraints, and direct use of known analytic rewards. These results show that explicit state prediction can provide a practical interface between learned dynamics and downstream control objectives, combining the flexibility of state-space model-based control with the representation power of modern world models.

\subsection*{Acknowledgements}
This work was supported by the Horizon Europe Project
TORNADO (GA 101189557).

\subsection*{AI use statement}
We used generative AI tools to polish the language of the manuscript and to assist with code generation and implementation; all AI-assisted code was manually reviewed and tested by the authors. We also used AI tools for literature retrieval and discovery, including searching for related work and checking whether closely related ideas or implementations had previously been reported. In addition, AI tools were used to inspect mathematical derivations and proofs for potential gaps or errors, with all final arguments independently verified by the authors. We take responsibility for the final content of this work, including all text, code, mathematical claims or artifacts produced with the aid of generative AI.

\subsection*{Reproducibility Statement} 
We provide detailed proofs of the theoretical results in Appendix~\ref{app:theory}, and report implementation details, computational setup, baseline sources, and all hyperparameters in Appendix~\ref{app:implementation_details}. Appendix~\ref{app:downstream} provides the complete experimental setups and implementation details for the downstream evaluations. Random seeds and evaluation protocols are reported for the corresponding experiments. Code, videos, and supplementary materials are available in the \href{https://github.com/Longyouyuan/S-TD-MPC}{repository}.

\bibliographystyle{iclr2027_conference}
\bibliography{iclr2027_conference}


\newpage
\appendix

\section{Theoretical Analysis}
\label{app:theory}
\subsection{Proof of Theorem~\ref{thm:planner_contraction}}
\label{app:proof_contraction}

\begin{lemma}[Fixed-sequence sensitivity]
\label{lem:fixed_sequence}
For any fixed MPC action sequence $\xi$,
\begin{equation}
\left|
\mathcal{J}_k(Q;x,\xi)
-
\mathcal{J}_k(Q';x,\xi)
\right|
\le
\gamma^k
\left\|
Q-Q'
\right\|_\infty .
\label{eq:fixed_sequence_bound}
\end{equation}
\end{lemma}

\begin{proof}
For a fixed MPC action sequence, the model rollout and predicted rewards are identical under $Q$ and $Q'$, and only the terminal bootstrap depends on the critic. By the assumed non-expansiveness of the terminal value operator, its difference is bounded by $\|Q-Q'\|_\infty$. Since the terminal value appears after $k$ discounts, \Eqref{eq:fixed_sequence_bound} follows.
\end{proof}

The $k=H$ case follows the standard multi-step lookahead contraction argument \citep{efroni2018beyond,efroni2019combine}. We reproduce the argument for completeness and to establish the basis for our $k<H$ extension, where the MPC selection horizon and value-backup horizon differ.

\begin{proof}[Proof of Theorem~\ref{thm:planner_contraction}]
For $k=H$, following the standard multi-step contraction argument, define the optimal $H$-step MPC value as
\[
V_H(Q;x)
=
\sup_{\xi}
\mathcal{J}_H(Q;x,\xi).
\]
Because the MPC objective and the $H$-step target use the same return,
\[
\begin{aligned}
\left|
V_H(Q;x)-V_H(Q';x)
\right|
&\le
\sup_{\xi}
\left|
\mathcal{J}_H(Q;x,\xi)
-
\mathcal{J}_H(Q';x,\xi)
\right| \\
&\le
\gamma^H
\left\|
Q-Q'
\right\|_\infty,
\end{aligned}
\]
where the first inequality follows from $|\sup f-\sup g|\le\sup|f-g|$ and the second from Lemma~\ref{lem:fixed_sequence}. Applying the outer Bellman discount and taking the supremum over $(x,a)$ gives
\[
\left\|
\mathcal{T}_{H|H}Q
-
\mathcal{T}_{H|H}Q'
\right\|_\infty
\le
\gamma^{H+1}
\left\|
Q-Q'
\right\|_\infty .
\]

For $k<H$, let
\[
\xi=\Phi_k\Psi_H(Q;x),
\qquad
\xi'=\Phi_k\Psi_H(Q';x).
\]
The $L_{\Psi,k}$-Lipschitz assumption means that, for a metric $d_k$ on the extracted MPC solutions,
\[
d_k(\xi,\xi')
\le
L_{\Psi,k}
\left\|
Q-Q'
\right\|_\infty,
\]
while the $L_{J,k}$-Lipschitz assumption gives
\[
\left|
\mathcal{J}_k(Q;x,\xi)
-
\mathcal{J}_k(Q;x,\xi')
\right|
\le
L_{J,k}d_k(\xi,\xi').
\]
Adding and subtracting $\mathcal{J}_k(Q';x,\xi)$ yields
\[
\begin{aligned}
&
\left|
\mathcal{J}_k(Q;x,\xi)
-
\mathcal{J}_k(Q';x,\xi')
\right|
\\
&\le
\left|
\mathcal{J}_k(Q;x,\xi)
-
\mathcal{J}_k(Q';x,\xi)
\right|
+
\left|
\mathcal{J}_k(Q';x,\xi)
-
\mathcal{J}_k(Q';x,\xi')
\right| \\
&\le
\left(
\gamma^k
+
L_{J,k}L_{\Psi,k}
\right)
\left\|
Q-Q'
\right\|_\infty,
\end{aligned}
\]
where the first term follows from Lemma~\ref{lem:fixed_sequence} and the second from the two Lipschitz assumptions above. Applying the outer discount $\gamma$ and taking the supremum gives
\[
\left\|
\mathcal{T}_{k|H}Q
-
\mathcal{T}_{k|H}Q'
\right\|_\infty
\le
\left(
\gamma^{k+1}
+
\gamma L_{J,k}L_{\Psi,k}
\right)
\left\|
Q-Q'
\right\|_\infty .
\]
Hence $\mathcal{T}_{k|H}$ is a contraction whenever $\gamma^{k+1}+\gamma L_{J,k}L_{\Psi,k}<1$.
\end{proof}

\subsection{Proof of Theorem~\ref{thm:stale_mpc_target}}
\label{app:proof_stale_mpc}

\begin{proof}
For the fixed replay state $\bar{s}'_i$, let $a_i^{(0)},\ldots,a_i^{(A_i)}$ denote the MPC actions across the $A_i$ planner updates between the cached and current versions, such that
\[
a_i^{(0)}=a_i^{\mathrm{cached}},
\qquad
a_i^{(A_i)}=a_i^{\mathrm{current}}.
\]
The bounded-drift assumption means that
\[
\left\|
a_i^{(m+1)}-a_i^{(m)}
\right\|_2
\le
\rho_i,
\qquad
m=0,\ldots,A_i-1.
\]
Therefore, by the triangle inequality,
\begin{equation}
\left\|
a_i^{\mathrm{current}}
-
a_i^{\mathrm{cached}}
\right\|_2
\le
\rho_i A_i.
\label{eq:mpc_action_drift_bound}
\end{equation}

For notational convenience, define $q_i(a)=Q^{-}(\bar{s}'_i,a)$. The $L_i$-Lipschitz gradient assumption means
\[
\left\|
\nabla_a q_i(a)
-
\nabla_a q_i(a')
\right\|_2
\le
L_i
\left\|
a-a'
\right\|_2 .
\]
Let
$\Delta a_i=a_i^{\mathrm{current}}-a_i^{\mathrm{cached}}$.
By the standard smoothness inequality,
\[
\begin{aligned}
\left|
q_i(a_i^{\mathrm{current}})
-
q_i(a_i^{\mathrm{cached}})
\right|
&\le
\left|
\nabla_a q_i(a_i^{\mathrm{cached}})^\top
\Delta a_i
\right|
+
\frac{L_i}{2}
\left\|
\Delta a_i
\right\|_2^2
\\
&\le
g_i
\left\|
\Delta a_i
\right\|_2
+
\frac{L_i}{2}
\left\|
\Delta a_i
\right\|_2^2,
\end{aligned}
\]
where the second inequality follows from Cauchy--Schwarz and the definition of $g_i$. Using \Eqref{eq:mpc_action_drift_bound} gives
\[
\left|
q_i(a_i^{\mathrm{current}})
-
q_i(a_i^{\mathrm{cached}})
\right|
\le
\rho_i A_i g_i
+
\frac{L_i\rho_i^2}{2}A_i^2.
\]

Finally, from the definition of $\mathcal{E}^{\mathrm{BT}}_i$, the reward terms cancel, yielding
\[
\mathcal{E}^{\mathrm{BT}}_i
=
\gamma
\left|
q_i(a_i^{\mathrm{cached}})
-
q_i(a_i^{\mathrm{current}})
\right|.
\]
Combining the above inequalities gives
\[
\mathcal{E}^{\mathrm{BT}}_i
\le
\gamma
\left(
\rho_i A_i g_i
+
\frac{L_i\rho_i^2}{2}A_i^2
\right),
\]
which proves \Eqref{eq:stale_mpc_target_bound}.
\end{proof}

\paragraph{From the bound to the practical reanalysis score.}
Consider a reanalysis batch $\mathcal{B}$ and define the batch-wise bounds
\[
\rho
=
\max_{i\in\mathcal{B}}\rho_i,
\qquad
L
=
\max_{i\in\mathcal{B}}L_i.
\]
Since $\rho_i\le\rho$ and $L_i\le L$, Theorem~\ref{thm:stale_mpc_target} implies
\[
\mathcal{E}^{\mathrm{BT}}_i
\le
\gamma
\left(
\rho A_i g_i
+
\frac{L\rho^2}{2}A_i^2
\right),
\qquad i\in\mathcal{B}.
\]
For ranking samples within the same batch, the common positive factor $\gamma L\rho^2/2$ does not affect their ordering. Dividing by this factor gives
\[
A_i^2
+
\frac{2}{L\rho}A_i g_i.
\]
The quantities $\rho$ and $L$ can in principle be estimated from repeated MPC solutions and local critic curvature. For example, $\rho$ may be approximated from successive MPC actions as $\hat{\rho}\approx \max \|a^{(m+1)}-a^{(m)}\|_2$, while $L$ can be estimated locally from critic gradients using $\hat{L}\approx \max \|\nabla_a Q(a+\delta a)-\nabla_a Q(a)\|_2/\|\delta a\|_2$, or from the spectral norm of the action Hessian when second-order information is available. However, these estimates require additional MPC evaluations or gradient/curvature computation. We therefore avoid estimating them explicitly and absorb their relative weighting into a single tunable coefficient $\beta$, yielding
\[
S_i
=
A_i^2
+
\beta A_i g_i,
\]
which is the priority used in \Eqref{eq:reanalyze_priority}.

\subsection{Bellman Target Error Bound for Multi-Step Backups}
\label{app:k_step_staleness}

For $k>0$, let $\mathbf a_{i,k}=(a_{i,0},\ldots,a_{i,k})$ denote the action sequence used by the backup. Starting from $x_{i,0}=(\bar{s}'_i,h(\tilde{s}'_i))$, where $\bar{s}'_i$ is the normalized next state, let $x_{i,j+1}=F(x_{i,j},a_{i,j})$, with $F$ denoting one complete world-model transition. Define
\begin{equation}
G_{i,k}(\mathbf a_{i,k})
=
\sum_{j=0}^{k-1}\gamma^jR(x_{i,j},a_{i,j})
+\gamma^kQ^{-}(x_{i,k},a_{i,k}),
\label{eq:k_step_return}
\end{equation}
so that $y_{i,k}=r_i+\gamma G_{i,k}(\mathbf a_{i,k})$. Let $\mathbf a_{i,k}^{\mathrm{cached}}$ and $\mathbf a_{i,k}^{\mathrm{current}}$ denote the cached and current sequences, and define
\[
\mathcal E^{\mathrm{BT}}_{i,k}
=
\gamma\left|
G_{i,k}(\mathbf a_{i,k}^{\mathrm{cached}})
-
G_{i,k}(\mathbf a_{i,k}^{\mathrm{current}})
\right|.
\]

Let $\nu_i$ denote the MPC version at which the cached target was generated. For each action position $j$, assume $\|a_{i,j}^{(m+1)}-a_{i,j}^{(m)}\|_2\le\rho_{i,j}$ for $m=\nu_i,\ldots,\nu_i+A_i-1$. Since $a_{i,j}^{(\nu_i)}=a_{i,j}^{\mathrm{cached}}$ and $a_{i,j}^{(\nu_i+A_i)}=a_{i,j}^{\mathrm{current}}$, the triangle inequality gives
\begin{equation}
\|a_{i,j}^{\mathrm{current}}-a_{i,j}^{\mathrm{cached}}\|_2
\le \rho_{i,j}A_i.
\label{eq:k_step_action_drift}
\end{equation}
Define the local sensitivity
\begin{equation}
g_{i,j}^{(k)}
=
\left\|
\nabla_{a_j}G_{i,k}(\mathbf a)
\big|_{\mathbf a=\mathbf a_{i,k}^{\mathrm{cached}}}
\right\|_2.
\label{eq:k_step_sensitivity}
\end{equation}

\begin{theorem}[Bellman Target Error Bound for $k>0$]
\label{thm:k_step_stale_mpc}
Suppose the block gradients satisfy
\[
\left\|
\nabla_{a_j}G_{i,k}(\mathbf a)
-
\nabla_{a_j}G_{i,k}(\mathbf b)
\right\|_2
\le
\sum_{\ell=0}^{k}
L_{i,j\ell}^{(k)}\|a_\ell-b_\ell\|_2 .
\]
Then
\begin{equation}
\mathcal E^{\mathrm{BT}}_{i,k}
\le
\gamma\left[
A_i\sum_{j=0}^{k}\rho_{i,j}g_{i,j}^{(k)}
+
\frac{A_i^2}{2}
\sum_{j=0}^{k}\sum_{\ell=0}^{k}
L_{i,j\ell}^{(k)}\rho_{i,j}\rho_{i,\ell}
\right].
\label{eq:k_step_stale_mpc_bound}
\end{equation}
\end{theorem}

\begin{proof}
Let $\Delta a_{i,j}=a_{i,j}^{\mathrm{current}}-a_{i,j}^{\mathrm{cached}}$ and $\Delta\mathbf a_i=(\Delta a_{i,0},\ldots,\Delta a_{i,k})$.
Define $\mathbf a(t)=\mathbf a_{i,k}^{\mathrm{cached}}+t\Delta\mathbf a_i$ and $\phi(t)=G_{i,k}(\mathbf a(t))$. By the chain rule and the fundamental theorem of calculus,
\[
G_{i,k}(\mathbf a_{i,k}^{\mathrm{current}})
-G_{i,k}(\mathbf a_{i,k}^{\mathrm{cached}})
=
\int_0^1\sum_{j=0}^{k}
\nabla_{a_j}G_{i,k}(\mathbf a(t))^\top\Delta a_{i,j}\,dt.
\]
Adding and subtracting the gradient at the cached sequence, applying Cauchy--Schwarz, and using the block-gradient assumption gives
\[
\begin{aligned}
\left|
G_{i,k}(\mathbf a_{i,k}^{\mathrm{current}})
-G_{i,k}(\mathbf a_{i,k}^{\mathrm{cached}})
\right|
\le&
\sum_{j=0}^{k}g_{i,j}^{(k)}\|\Delta a_{i,j}\|_2
+
\int_0^1 t
\sum_{j=0}^{k}\sum_{\ell=0}^{k}
L_{i,j\ell}^{(k)}
\|\Delta a_{i,j}\|_2\|\Delta a_{i,\ell}\|_2\,dt .
\end{aligned}
\]
Since $\int_0^1t\,dt=1/2$ and
$\|\Delta a_{i,j}\|_2\le\rho_{i,j}A_i$ from
\Eqref{eq:k_step_action_drift},
\[
\left|
G_{i,k}(\mathbf a_{i,k}^{\mathrm{current}})
-G_{i,k}(\mathbf a_{i,k}^{\mathrm{cached}})
\right|
\le
A_i\sum_{j=0}^{k}\rho_{i,j}g_{i,j}^{(k)}
+
\frac{A_i^2}{2}
\sum_{j=0}^{k}\sum_{\ell=0}^{k}
L_{i,j\ell}^{(k)}\rho_{i,j}\rho_{i,\ell}.
\]
Multiplying by the outer Bellman discount $\gamma$ proves \Eqref{eq:k_step_stale_mpc_bound}.
\end{proof}

When $k=0$, $G_{i,0}(a)=Q^{-}(x_{i,0},a)$ and the sums contain only $j=\ell=0$. With $\rho_{i,0}=\rho_i$, $g_{i,0}^{(0)}=g_i$, and $L_{i,00}^{(0)}=L_i$, the bound reduces exactly to
\[
\mathcal E^{\mathrm{BT}}_i
\le
\gamma\left(
\rho_iA_i g_i+\frac{L_i\rho_i^2}{2}A_i^2
\right),
\]
recovering Theorem~\ref{thm:stale_mpc_target}. For $k>0$, the bound requires sensitivities for all actions and cross-step smoothness terms, which require differentiation through the multi-step world-model rollout. We therefore use the $k=0$ bound for practical reanalysis.

\section{Implementation Details of Main Experiments}
\label{app:implementation_details}
This section provides the implementation details for all experiments reported in Section~\ref{sec:experimental_results}, including S-TD-MPC and all baseline methods. S-TD-MPC is implemented based on the official TD-MPC2 codebase\footnote{\label{fn:tdmpc2}\url{https://github.com/nicklashansen/tdmpc2}} and retains the default TD-MPC2 hyperparameters unless otherwise specified. The same configuration is used across all previously demonstrated tasks. The complete hyperparameter settings of S-TD-MPC are summarized in Table~\ref{tab:hyperparameters}. All experiments are conducted on a single NVIDIA A100-SXM-64GB GPU with an Intel Xeon Platinum 8358 CPU @ 2.60\,GHz. Taking Dog-Run as a representative example, training S-TD-MPC for 4M environment steps requires approximately 20 hours.

For MRS.Q, we rerun the official implementation\footnote{\url{https://github.com/facebookresearch/MRSQ}} and extend training from the originally reported 1M environment steps to 4M environment steps, using exactly the released hyperparameters without any modification. For BOOM, BMPC, and TD-MPC2, we report the baseline results released by BOOM, which are obtained using the official repositories of BOOM\footnote{\url{https://github.com/molumitu/BOOM_MBRL}}, BMPC\footnote{\url{https://github.com/wertyuilife2/bmpc}}, and TD-MPC2\textsuperscript{\hyperref[fn:tdmpc2]{\ref*{fn:tdmpc2}}}, respectively.

Table~\ref{tab:computational_cost} further compares the model size and training time of S-TD-MPC and MRS.Q on Dog-Run and Humanoid-Run. Both methods are trained for 4M environment steps, and the reported training time is averaged over three seeds.

\begin{table}[h]
    \centering
    \caption{
        Model size and wall-clock training time on Dog-Run and
        Humanoid-Run. Training time is averaged over three runs
        of 4M environment steps each.
    }
    \label{tab:computational_cost}
    \small
    \setlength{\tabcolsep}{7pt}
    \renewcommand{\arraystretch}{1.08}

    \begin{tabular}{lcc|cc}
        \toprule
        & \multicolumn{2}{c}{Dog-Run}
        & \multicolumn{2}{c}{Humanoid-Run} \\
        \midrule
        \textit{Method}
        & Params (M) & Time (h)
        & Params (M) & Time (h) \\
        \midrule
        S-TD-MPC
        & \textbf{5.92} & \textbf{19.9}
        & \textbf{5.09} & \textbf{16.2} \\
        MRS.Q
        & 10.30 & 31.9
        & 10.20 & 31.6 \\
        \bottomrule
    \end{tabular}
\end{table}

\newpage
\begin{table}[h]
\centering
\caption{Hyperparameter settings of S-TD-MPC.}
\label{tab:hyperparameters}
\small
\setlength{\tabcolsep}{6pt}
\renewcommand{\arraystretch}{1.08}
\resizebox{\linewidth}{!}{
\begin{tabular}{ll|ll}
\toprule
\textbf{Hyperparameter} & \textbf{Value}
& \textbf{Hyperparameter} & \textbf{Value} \\
\midrule

\multicolumn{4}{l}{\textbf{Training}} \\
Learning rate & $3\times10^{-4}$
& Replay batch size & $256$ \\
Replay buffer size & $1{,}000{,}000$
& Environment steps & $4{,}000{,}000$ \\
Optimizer & Adam
& Gradient clipping norm & $20$ \\
Target network update rate $\tau$ & $0.01$
& Temporal weighting $\rho$ & $0.5$ \\
Evaluation frequency & $50{,}000$
& Evaluation episodes & $10$ \\
Random seeds & $3$
& & \\

\midrule
\multicolumn{4}{l}{\textbf{World Model}} \\
Reward loss coefficient $\lambda_r$ & $0.1$
& Value loss coefficient $\lambda_Q$ & $0.1$ \\
State loss coefficient $\lambda_s$ & $0.25$
& State loss temporal weight $\rho_s$ & $0.5$ \\
State input clip $c$ & $100$
& Residual bound $\delta_{\max}$ & $100$ \\
Number of value bins & $101$
& & \\

\midrule
\multicolumn{4}{l}{\textbf{Planner}} \\
Planning horizon $H$ & $3$
& MPPI iterations & $6$ ($8$ if $|\mathcal{A}|\geq20$) \\
Population size & $512$
& Number of elites & $64$ \\
Policy-prior samples & $24$
& Temperature & $0.5$ \\
Minimum planner std & $0.05$
& Maximum planner std & $2$ \\
MPC backup depth $k$ & $0$
& Target-action noise $\eta$ & $1.0$ \\

\midrule
\multicolumn{4}{l}{\textbf{Policy Distillation}} \\
KL coefficient $\lambda_{\mathrm{KL}}$ & $1.0$
& Entropy coefficient $\lambda_{\mathcal H}$ & $10^{-4}$ \\

\midrule
\multicolumn{4}{l}{\textbf{Reanalysis}} \\
Reanalysis interval & $10$
& Reanalysis batch size & $20$ \\
Sensitivity weight $\beta$ & $10^{4}$
& & \\

\midrule
\multicolumn{4}{l}{\textbf{Architecture}} \\
Encoder layers & $2$
& Feature dimension & $512$ \\
Encoder hidden dimension & $256$
& MLP hidden dimension & $512$ \\
Dynamics layers & $2$
& Q-function dropout rate & $0.01$ \\
MLP activation & Mish
& MLP normalization & LayerNorm \\
SimNorm dimension & $8$
& Number of Q-functions & $5$ \\

\bottomrule
\end{tabular}
}
\end{table}

\newpage

\newpage
\begin{revblock}
\section{Implementation Details of Architecture and Training Ablations}
\label{app:architecture_ablation}

We provide implementation details for the three ablation variants evaluated in Fig.~\ref{fig:ablation_architecture_objectives}. Unless otherwise specified, all variants follow the S-TD-MPC hyperparameters in Table~\ref{tab:hyperparameters}.

\paragraph{No-Z Dynamics.}
This variant removes the auxiliary latent feature $z=h(\tilde{s})$ only from the dynamics model. State transitions are predicted from the normalized physical state and action, while the reward, value, and policy networks continue to use $[\tilde{s};z]$. The dynamics model retains two hidden layers of width 512, with only its input dimension reduced. All training objectives, MPC-based value targets, policy distillation, and reanalysis settings remain unchanged.

\paragraph{State-Only.}
This variant removes the auxiliary feature encoder entirely, so that the dynamics, reward, value, and policy networks operate directly on the normalized physical state. To control for network capacity, we increase the hidden width of all four types of MLPs: dynamics, reward, policy, and Q-networks. Each network retains two hidden layers, with a common hidden width of 693 for Dog and 712 for Humanoid. This results in a total parameter-count difference of less than 0.1\% compared with S-TD-MPC. The state prediction loss, MPC-based value targets, policy distillation, and reanalysis settings remain unchanged.

\paragraph{Original Objectives.}
This variant retains the complete S-TD-MPC architecture, including direct physical-state propagation and auxiliary latent features, but restores the original TD-MPC2 value and policy objectives. Specifically, the critic uses policy-sampled actions for Bellman bootstrapping instead of MPC actions, while the policy is trained through Q-value maximization with entropy regularization ($\alpha=10^{-4}$) rather than MPC distribution distillation. The original TD-MPC2 squashed Gaussian policy is also restored. Accordingly, MPC target-action noise is disabled ($\eta=0$), and reanalysis is turned off because cached MPC targets are no longer used for learning. The state prediction loss, reward and value loss coefficients, and online MPC planning settings remain unchanged.

\paragraph{Experimental Setup.}
All three ablations are evaluated on Dog-Trot, Dog-Run, Humanoid-Walk, and Humanoid-Run for 4M environment steps (2M agent steps with action repeat 2), using three random seeds. All variants use a planning horizon of $H=3$, 512 MPPI samples, 64 elites, and 24 policy-prior trajectories. The learning rate, replay batch size, state normalization, and world-model loss coefficients follow Table~\ref{tab:hyperparameters}. No-Z Dynamics and State-Only retain the MPC-based value backup ($k=0$), policy distillation, and reanalysis procedure of S-TD-MPC, while Original Objectives uses the original TD-MPC2 training objectives as described above.

\end{revblock}

\newpage
\begin{revblock}
\section{Multi-Step Physical-State Prediction Error}
\label{app:state_prediction_error}
\end{revblock}

\paragraph{Evaluation setup.}
\rev{We evaluate one-step and multi-step physical-state prediction errors for S-TD-MPC, No-Z Dynamics, and the latent-decoder baseline on Dog-Run and Humanoid-Run.
For each method, we use three independently trained checkpoints and collect trajectories using their corresponding MPC controllers.
Starting from a real physical state, each model recursively predicts future states using the recorded action sequences without intermediate ground-truth corrections.
We evaluate prediction horizons from 1 to 25 steps, covering both the training and planning horizon $H=3$ and the longer horizon $H=15$ used in downstream transfer.
Prediction errors are measured using normalized RMSE over all physical-state coordinates, with a shared normalization scale estimated from separate calibration trajectories.
We report the mean and standard deviation across three training seeds.}

\begin{figure}[h]
    \centering
    \revfigbox{%
        \centering
        \includegraphics[width=0.6\linewidth]{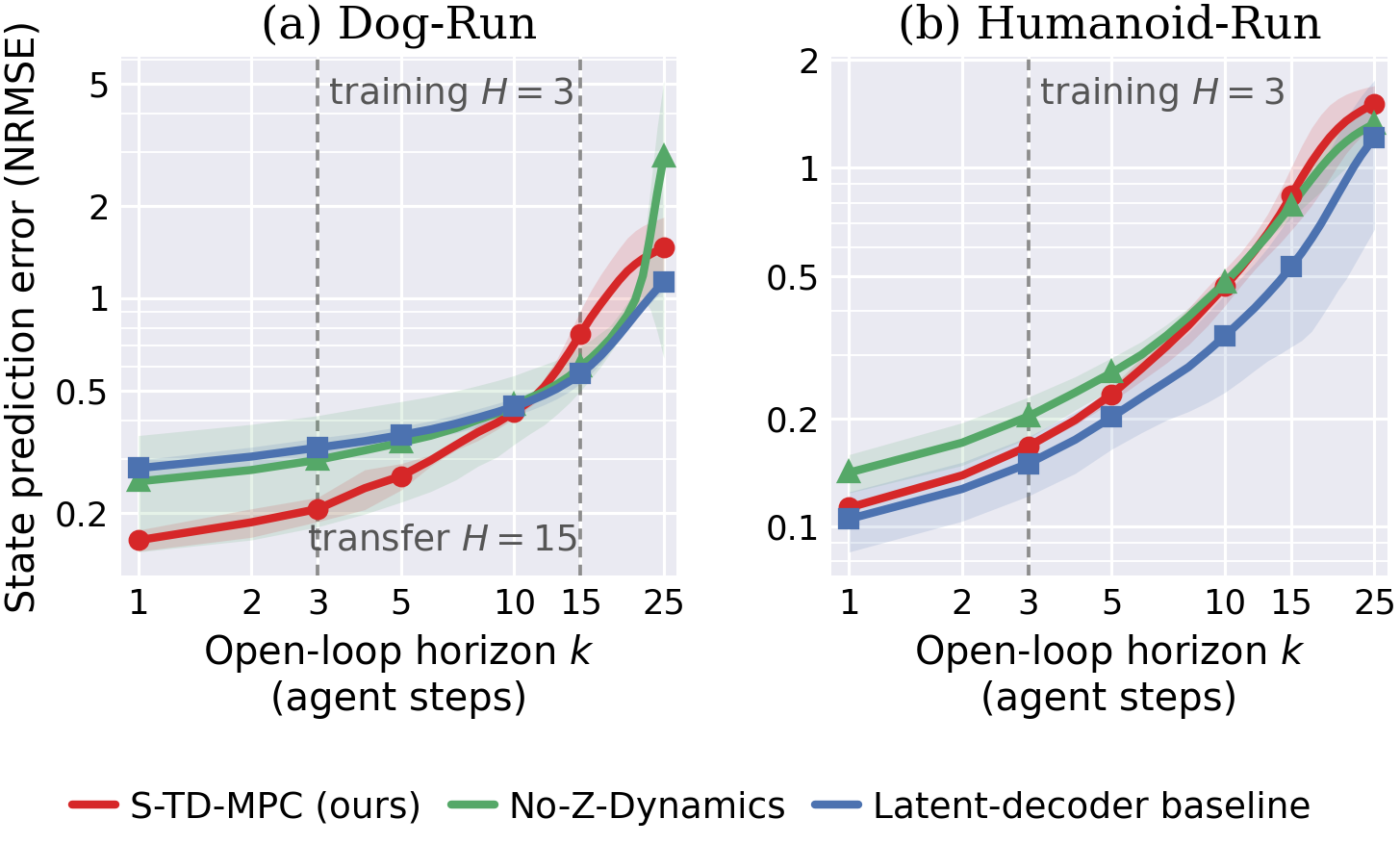}
        \caption{\rev{\textbf{Multi-step physical-state prediction error on Dog-Run and Humanoid-Run.} Each model is evaluated on trajectories generated by its own MPC controller. Solid lines show mean normalized RMSE, and shaded regions indicate $\pm1$ standard deviation across three training seeds.}}
        \label{fig:prediction_error_own}
    }
    \vspace{-0.1cm}
\end{figure}

\paragraph{Prediction accuracy on MPC trajectories.}
\rev{Figure~\ref{fig:prediction_error_own} compares the prediction errors of the three methods on trajectories generated by their own MPC controllers.
On Dog-Run, S-TD-MPC achieves the lowest prediction error within the training horizon $H=3$, reducing NRMSE by approximately 31\% compared with No-Z Dynamics and 37\% compared with the latent-decoder baseline.
On Humanoid-Run, S-TD-MPC also outperforms No-Z Dynamics at $H=3$, although the latent-decoder baseline achieves slightly lower prediction errors.
As the prediction horizon increases, errors grow for all methods, and S-TD-MPC does not consistently maintain its short-horizon advantage.
At $H=15$, the latent-decoder baseline achieves lower prediction errors on both tasks.
These results suggest that incorporating auxiliary latent features may benefit dynamics prediction around the training horizon $H=3$ on trajectories generated by each model's own MPC controller, although this advantage does not consistently extend to longer open-loop rollouts.}

\begin{figure}[h]
    \centering
    \revfigbox{%
        \centering
        \includegraphics[width=\linewidth]{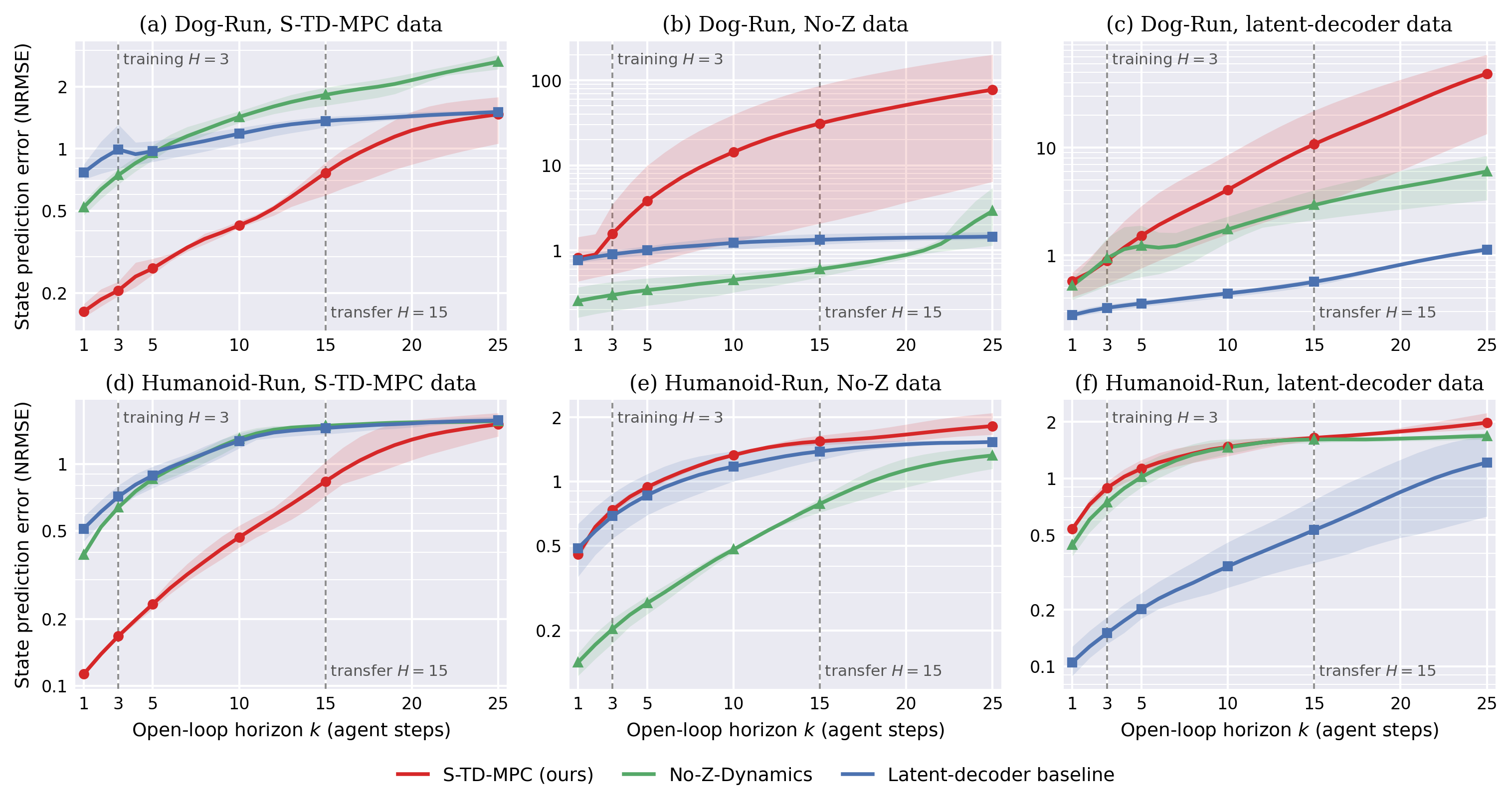}
        \caption{\rev{\textbf{Physical-state prediction errors across different trajectory distributions.} The three models are evaluated on identical real trajectories and action sequences generated by S-TD-MPC, No-Z Dynamics, and the latent-decoder baseline, respectively. Results are shown for Dog-Run and Humanoid-Run. Solid lines show mean normalized RMSE, and shaded regions indicate the minimum and maximum values across three trajectory-source seeds.}}
        \label{fig:prediction_error_cross}
    }
    \vspace{-0.1cm}
\end{figure}

\paragraph{Effect of trajectory distribution.}
\rev{Since different controllers generate different state-action distributions, we further evaluate all three models using identical real trajectories and action sequences.
Figure~\ref{fig:prediction_error_cross} shows that each model predicts its own trajectories most accurately.
Notably, S-TD-MPC exhibits rapidly increasing errors on Dog-Run trajectories generated by No-Z Dynamics and the latent-decoder baseline (Figures~\ref{fig:prediction_error_cross}(b) and (c)).
These trajectories may visit state-action regions \mbox{insufficiently} covered by S-TD-MPC's training data, where small modeling errors can accumulate and amplify through recursive prediction.
This suggests that accurate short-horizon dynamics prediction does not necessarily imply robust long-horizon generalization across different trajectory distributions.}

\newpage
\section{Downstream task details}
\label{app:downstream}

\subsection{Latent-Decoder Baseline}
\label{app:latent_decoder_baseline}

To provide a direct reconstruction-based baseline for the downstream experiments, we construct a latent-decoder variant of S-TD-MPC. The purpose of this baseline is twofold: it provides physical-state predictions that can be used by the same downstream objectives and constraints as S-TD-MPC, while also representing the alternative strategy of recovering physical semantics from a latent world model through an auxiliary decoder.

\paragraph{Baseline design and comparison.}
\begin{wrapfigure}[13]{r}{0.43\linewidth}
  \vspace{-\intextsep}
  \centering
  \includegraphics[width=\linewidth]{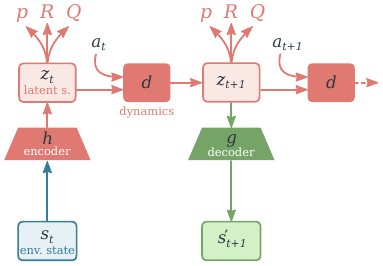}
  \caption{\textbf{Latent-decoder baseline.}}
  \label{fig:latent-decoder-baseline}
\end{wrapfigure}
The baseline retains the same planner-consistent training framework, MPC-based value learning, policy training, and reanalysis procedure as S-TD-MPC, but replaces explicit state propagation with a TD-MPC2-style recursive latent dynamics model. 
An additional decoder maps each imagined latent state back to the physical state space as shown in Fig.~\ref{fig:latent-decoder-baseline}. Thus, the key difference is how state-space predictions are obtained: S-TD-MPC uses the physical state itself as the rollout variable, whereas the baseline first propagates the latent state and subsequently reconstructs the corresponding physical state.

\begin{figure}[h]
    \centering
    \includegraphics[width=1.0\linewidth]
    {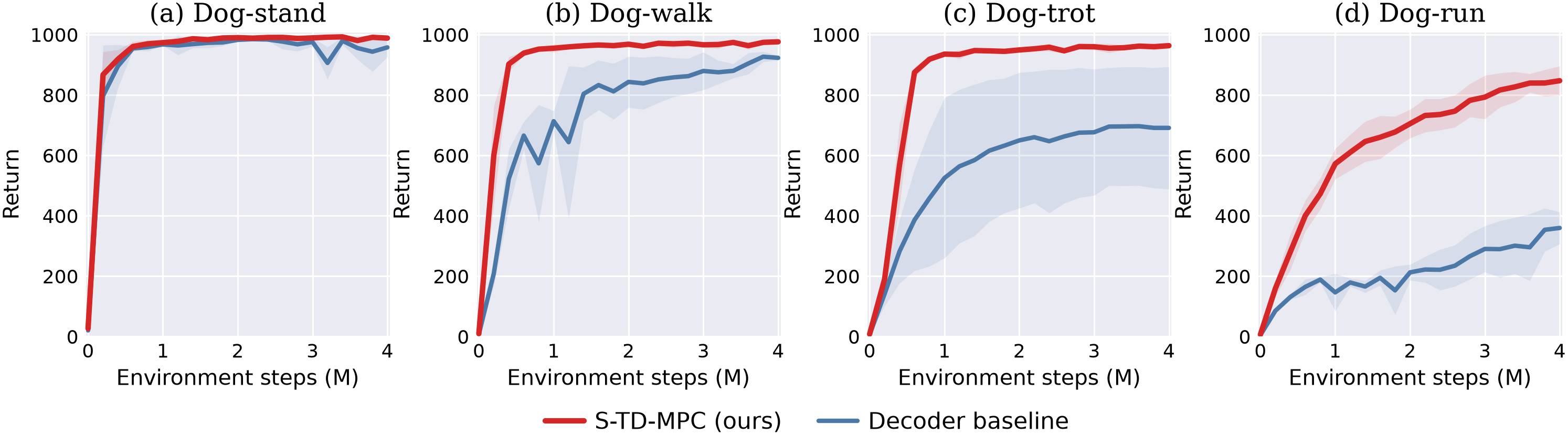}
    \caption{
    \textbf{Training curves for S-TD-MPC and the latent-decoder baseline on the four standard Dog tasks.}
    The baseline uses recursive latent dynamics and reconstructs physical states
    with an auxiliary decoder, whereas S-TD-MPC directly propagates the physical
    state. Solid lines denote mean episodic return over three seeds, and shaded
    regions show $\pm1$ standard deviation.
    }
    \label{fig:latent_decoder_vs_stdmpc_dog_tasks}
\end{figure}

Figure~\ref{fig:latent_decoder_vs_stdmpc_dog_tasks} compares the standard training performance of S-TD-MPC and the latent-decoder baseline on the four Dog tasks. The latent-decoder baseline remains competitive on Dog-Stand and performs reasonably well on Dog-Walk, but its performance degrades substantially on the more challenging Dog-Trot and Dog-Run tasks. In contrast, S-TD-MPC maintains strong performance across all four tasks. This trend echoes the observations summarized in the Introduction: reconstruction-based approaches can remain effective on relatively simple control problems, but their performance can deteriorate substantially in more challenging high-dimensional control settings \citep{matthies2023model,hansen2022temporal,zhao2023simplified,scannell2025discrete}. Here, the degradation becomes particularly pronounced as the required locomotion behavior becomes more dynamic. These results further motivate directly propagating the physical state rather than recovering it afterwards through an auxiliary decoder. We nevertheless retain the latent-decoder model as the main comparison in the downstream experiments, since both approaches expose physical-state predictions to the planner and therefore support the same downstream objectives.

\paragraph{Implementation details.}
The latent-decoder baseline is implemented within the same training and planning framework as S-TD-MPC. The explicit state dynamics of S-TD-MPC are replaced by TD-MPC2-style recursive latent dynamics, while an additional MLP decoder maps each imagined latent state to the normalized physical state. The decoder consists of two hidden layers with the same hidden dimension as the other prediction heads and is supervised on recursively imagined latent states produced by the learned dynamics, rather than only on latent representations encoded directly from ground-truth states. All planner, MPC-based value learning, policy distillation, reanalysis, and optimization settings follow S-TD-MPC unless otherwise specified. The latent-decoder-specific hyperparameters are summarized in Table~\ref{tab:latent_decoder_hyperparameters}.

\begin{table}[h]
\centering
\caption{Latent-decoder-specific hyperparameters. All remaining settings follow the S-TD-MPC configuration in Table~\ref{tab:hyperparameters}.}
\label{tab:latent_decoder_hyperparameters}
\small
\setlength{\tabcolsep}{7pt}
\renewcommand{\arraystretch}{1.08}

\begin{tabular}{lc}
\toprule
\textbf{Hyperparameter} & \textbf{Value} \\
\midrule
Latent consistency coefficient & $20$ \\
Decoder state-loss coefficient & $0.25$ \\
Decoder temporal weight $\rho_{\mathrm{dec}}$ & $0.5$ \\
State-normalization freeze updates & $10{,}000$ \\
State-normalization clipping threshold & $100$ \\
State-normalization epsilon & $10^{-5}$ \\
State-normalization minimum std & $10^{-3}$ \\
\bottomrule
\end{tabular}
\end{table}

\subsection{Zero-Shot Task Transfer}
\label{app:Zero-Shot Task Transfer}
A central advantage of model-based control is the separation between system dynamics and task objectives: once a sufficiently accurate dynamics model is available, MPC can in principle solve a new task by replacing the cost function and replanning, without relearning the dynamics. This modularity is largely lost in latent TD-MPC methods, where imagined trajectories have no direct physical-state semantics and the learned reward and value functions are tied to the training objective. Consequently, even when two tasks share exactly the same physical system, changing the objective typically requires additional learning. Explicit state prediction restores this interface between the learned dynamics and the task objective. We therefore study whether a model trained for one Dog locomotion objective can be directly reused for another by replacing the planning reward, without any target-task training or parameter updates.

\paragraph{Transfer setup and results.}
We consider Dog-Run, Dog-Trot, Dog-Walk, and Dog-Stand, which share the same physical dynamics but differ in their reward functions. For each source--target pair, we freeze the source-task model and perform no additional training on the target task. Because the learned critic $Q$ is tied to the source-task objective and is therefore no longer valid after the reward changes, we remove the terminal $Q$ bootstrap during transfer. MPC instead evaluates the analytic reward of the target task directly along the predicted physical-state trajectory. To compensate for the absence of terminal value prediction, we increase the planning horizon from $H=3$ during training to $H=15$ during transfer. We evaluate all $4\times3=12$ directed source--target transfers. As a comparison, we use the latent-decoder baseline introduced above, which reconstructs physical states from imagined latent trajectories and therefore permits the same analytic target reward to be evaluated during planning.

Table~\ref{tab:dog_transfer} shows that S-TD-MPC achieves higher return on 10 of the 12 transfer directions, with an average off-diagonal return of $701.8$ compared with $533.9$ for the latent-decoder baseline. The results also reveal a pronounced asymmetry across source tasks. Models trained on more dynamic behaviors generally transfer more successfully to slower objectives than the reverse; for example, models trained on Dog-Run transfer substantially better to Trot, Walk, and Stand than a Dog-Stand model transfers to locomotion objectives. This asymmetry is consistent with the state--action coverage induced by the source task: running exposes the learned dynamics to a broader range of joint configurations, velocities, contacts, and actions, whereas standing occupies a much narrower region of the state--action space. Consequently, transfer from a narrow source distribution to a more dynamic target requires planning increasingly far outside the data distribution on which the dynamics were learned. 
The strong Run-to-Walk result of the latent-decoder baseline is largely incidental: because its Dog-Run model fails to learn fast running and instead produces much slower locomotion, its behavior happens to match the Dog-Walk objective particularly well.
Overall, the results demonstrate that the learned dynamics can support zero-shot reuse across new objectives, especially when the target behavior is not too far from the source task. Performance degrades as the behavioral gap increases, showing that shared dynamics alone are not sufficient for reliable transfer: the source-task experience must also provide adequate coverage of the state--action regions required by the new objective. This further highlights the importance of broad exploration during training, since richer behavioral coverage directly expands the set of downstream objectives that a learned dynamics model can support without retraining.

\begin{table}[h]
    \centering
    \caption{
        \textbf{Cross-task transfer results on Dog locomotion tasks.}
        Source denotes the training task, and Target denotes
        the evaluation task. Shaded cells report performance
        on the original task; unshaded cells report transfer
        performance. Bold indicates the higher mean return
        between the two methods for each transfer pair.
    }
    \label{tab:dog_transfer}
    \small
    \setlength{\tabcolsep}{5pt}
    \renewcommand{\arraystretch}{1.12}

    \begin{tabular}{@{}llcccc@{}}
        \toprule
        & & \multicolumn{4}{c}{Target} \\
        \cmidrule(lr){3-6}
        Source & Method & Run & Trot & Walk & Stand \\
        \midrule

        Run & S-TD-MPC
        & \origcell{$\score{891.51}{10.06}$}
        & $\bestscore{911.21}{10.61}$
        & $\score{676.19}{19.63}$
        & $\score{942.18}{1.09}$ \\
        & Baseline
        & \origcell{$\score{322.68}{4.61}$}
        & $\score{644.53}{2.89}$
        & $\bestscore{922.49}{15.73}$
        & $\bestscore{947.62}{5.74}$ \\

        \addlinespace[5pt]
        Trot & S-TD-MPC
        & $\bestscore{471.21}{4.05}$
        & \origcell{$\score{972.19}{4.56}$}
        & $\bestscore{910.23}{5.71}$
        & $\bestscore{982.35}{5.39}$ \\
        & Baseline
        & $\score{455.76}{14.77}$
        & \origcell{$\score{931.42}{11.17}$}
        & $\score{524.50}{75.62}$
        & $\score{912.54}{32.28}$ \\

        \addlinespace[5pt]
        Walk & S-TD-MPC
        & $\bestscore{324.90}{1.86}$
        & $\bestscore{626.83}{6.61}$
        & \origcell{$\score{985.16}{6.95}$}
        & $\bestscore{989.24}{0.59}$ \\
        & Baseline
        & $\score{275.91}{22.73}$
        & $\score{410.15}{38.80}$
        & \origcell{$\score{941.76}{39.91}$}
        & $\score{884.77}{93.13}$ \\

        \addlinespace[5pt]
        Stand & S-TD-MPC
        & $\bestscore{274.11}{4.90}$
        & $\bestscore{432.53}{42.67}$
        & $\bestscore{880.76}{31.07}$
        & \origcell{$\score{998.96}{0.41}$} \\
        & Baseline
        & $\score{198.87}{5.31}$
        & $\score{146.60}{8.37}$
        & $\score{82.77}{27.28}$
        & \origcell{$\score{980.19}{1.50}$} \\

        \bottomrule
    \end{tabular}
\end{table}

\paragraph{Implementation details.}
We use a single transfer configuration for all source--target pairs and for both S-TD-MPC and the latent-decoder baseline. During transfer, MPC uses a planning horizon of $15$, $6$ MPPI iterations, $256$ sampled trajectories, $32$ elites, and $24$ policy-prior trajectories, with temperature $0.5$, maximum action-distribution standard deviation $2.0$, and action scale $1.0$. The terminal critic is disabled and candidate trajectories are ranked solely by the accumulated analytic reward of the target task. We evaluate each transfer over three episodes. All model parameters remain frozen throughout evaluation.

\subsection{Deployment-Time State Constraints}
\label{app:Deployment-Time State Constraints}
Constraint handling is another central advantage of MPC and is particularly important in robotics, where controllers may need to avoid unsafe regions, respect workspace boundaries, or maintain the robot within prescribed physical configurations. Such constraints are naturally defined in the physical state space and can be modified at deployment time without retraining the underlying dynamics model. This capability is difficult to exploit with purely latent rollouts whose coordinates have no direct physical meaning. We evaluate whether the explicit state predictions of S-TD-MPC can be used directly for deployment-time constraints without any additional learning. We consider two complementary settings: spatial constraints on the robot trajectory and joint-pose constraints on the robot itself.
\rev{
In both settings, constraints are incorporated into the MPC objective through soft penalties rather than hard constraints, allowing flexible deployment-time constraint handling without retraining the learned model.
}

\subsubsection{Spatial Constraints}

\paragraph{Setup and results.}
We impose deployment-time spatial constraints on the predicted Dog-Trot trajectory without modifying or retraining the learned model. We consider two corridor geometries. The straight corridor is an infinite strip with a half-width of $4$\,m, while the sinusoidal corridor has a half-width of $8$\,m around a sinusoidal centerline with amplitude $8$\,m, wavelength $50$\,m, and zero phase. During MPC, candidate trajectories are evaluated using the original locomotion objective together with penalties defined on their predicted spatial positions, with increasingly large penalties applied near and beyond the corridor boundary. We disable the terminal critic because it is unconstrained and does not account for the deployment-time spatial objective. To compensate for the resulting loss of terminal value guidance, we extend the planning horizon from the training horizon $H=3$ to $H=15$ for the straight corridor and $H=25$ for the more demanding sinusoidal corridor.

\begin{figure}[h]
    \centering
    \includegraphics[width=1.0\linewidth]{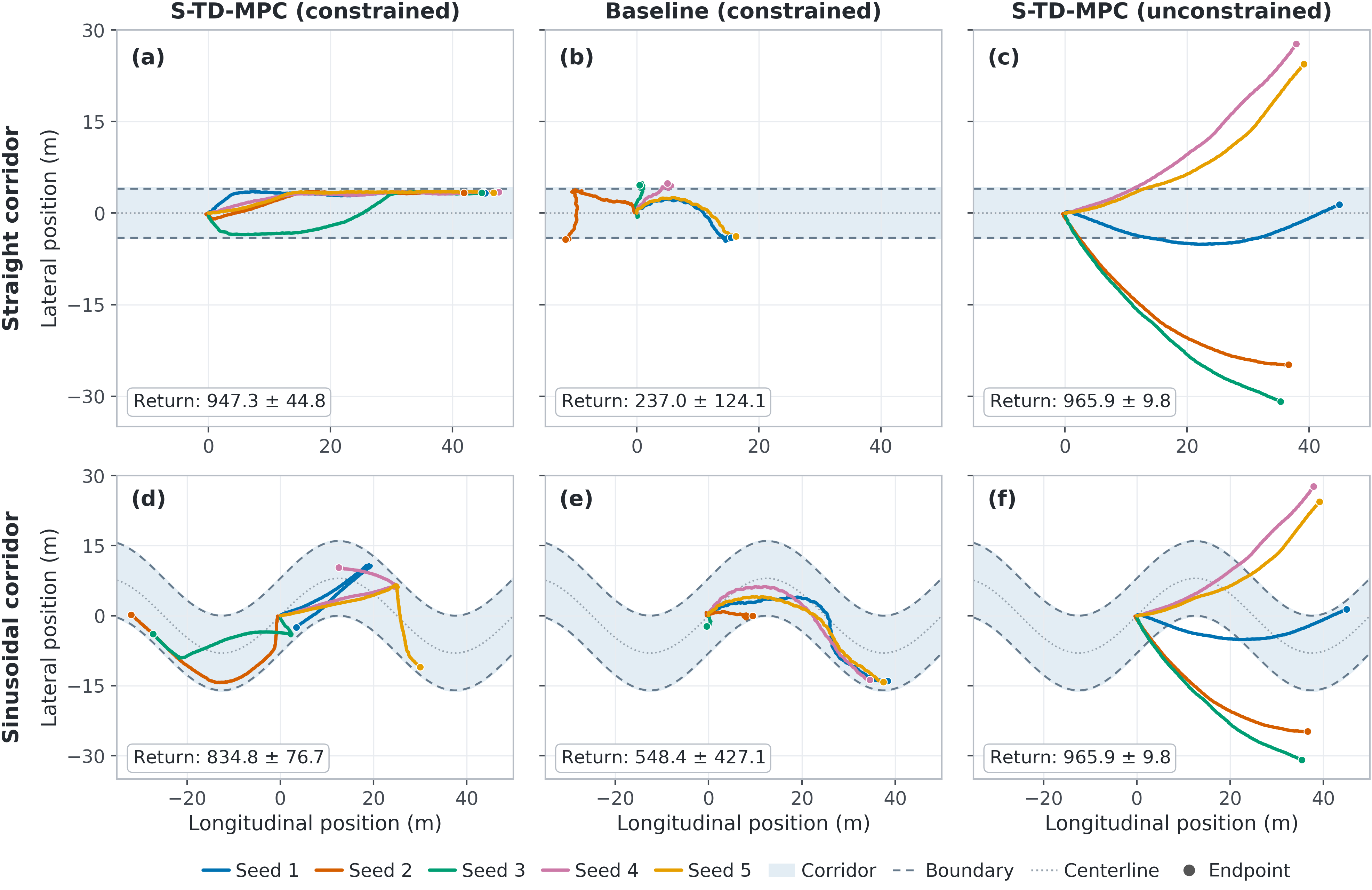}
    \caption{\textbf{Deployment-time spatial constraints on Dog-Trot.} Trajectories from five evaluation seeds are shown for a straight corridor (top) and a sinusoidal corridor (bottom). S-TD-MPC directly evaluates the corridor constraints on predicted physical states during planning. The latent-decoder baseline applies the same constraints to reconstructed states, while the unconstrained S-TD-MPC controller uses the original objective only. Shaded regions denote the feasible corridors, dashed lines their boundaries, and dotted lines their centerlines.}
    \label{fig:combined_corridor_trajectories}
\end{figure}

Figure~\ref{fig:combined_corridor_trajectories} shows that S-TD-MPC can reshape its behavior at deployment time to satisfy both spatial constraints. In the straight corridor, the constrained controller keeps all trajectories within the narrow strip while retaining a return of $947.3\pm44.8$, close to the unconstrained return of $965.9\pm9.8$. The sinusoidal corridor requires a substantially larger deviation from the nominal Dog-Trot behavior, yet the constrained controller follows the curved feasible region across seeds and achieves $834.8\pm76.7$. In contrast, the unconstrained controller frequently leaves both corridors despite achieving high task return, confirming that the observed behavior is induced by the deployment-time constraint rather than by the original policy. The latent-decoder baseline is considerably less reliable: although reconstructed states allow the same constraints to be evaluated, it achieves only $237.0\pm124.1$ in the straight corridor and $548.4\pm427.1$ in the sinusoidal corridor, with substantially less consistent forward progress. These results show that explicit access to physical-state predictions is useful not only for specifying constraints, but also for enforcing them while preserving the original control objective.

\paragraph{Implementation details.}
The original DMC Dog observation does not contain the global planar position of the robot. To introduce spatial constraints without changing the observation space or retraining the world model, we obtain the current global $(x,y)$ position directly from the MuJoCo simulator at each real environment step and use it only as an anchor for planning. During each imagined MPC rollout, future planar positions are reconstructed by integrating the torso-velocity components predicted by the world model from this current position. Corridor penalties are then evaluated on these reconstructed positions at every imagined step. Thus, the spatial information required by the constraint is introduced entirely at deployment time: the learned model remains unchanged and predicts the same physical state variables as during training, while global position is recovered deterministically from its predicted velocities. The same trained Dog-Trot checkpoint is used for all spatial-constraint experiments, with no parameter updates during evaluation. Table~\ref{tab:spatial_constraint_hyperparameters} summarizes the corridor geometry and MPC settings.

\begin{table}[h]
\centering
\caption{Deployment-time spatial-constraint settings on Dog-Trot.}
\label{tab:spatial_constraint_hyperparameters}
\small
\setlength{\tabcolsep}{6pt}
\renewcommand{\arraystretch}{1.08}
\begin{tabular}{lcc}
\toprule
\textbf{Parameter} & \textbf{Straight} & \textbf{Sinusoidal} \\
\midrule
Corridor half-width (m) & $4$ & $8$ \\
Centerline amplitude (m) & -- & $8$ \\
Centerline wavelength (m) & -- & $50$ \\
Centerline phase & -- & $0$ \\
Planning horizon & $15$ & $25$ \\
Samples & $512$ & $512$ \\
Centerline penalty & $0$ & $0.03$ \\
Lateral-velocity penalty & $2.0$ & $0$ \\
Action-prior weight & $2.0$ & $0.3$ \\
Boundary margin (m) & $0.5$ & $2.0$ \\
Boundary penalty & $1000$ & $10$ \\
Outside quadratic penalty & $20{,}000$ & $100{,}000$ \\
Outside fixed penalty & $100$ & $10{,}000$ \\
Terminal $Q$ & No & No \\
\bottomrule
\end{tabular}
\end{table}

\subsubsection{Joint-Space Constraints}
Joint-space constraints provide a complementary test of deployment-time state control. Such constraints are important in robotics for safety and posture regulation. Note that the actions are joint torques rather than direct joint-angle commands. We evaluate this on Dog-Run by constraining the back-left leg and neck  while retaining the original locomotion objective.

\paragraph{Leg constraint.}

\begin{figure}[h]
    \centering
    \includegraphics[width=0.5\linewidth]{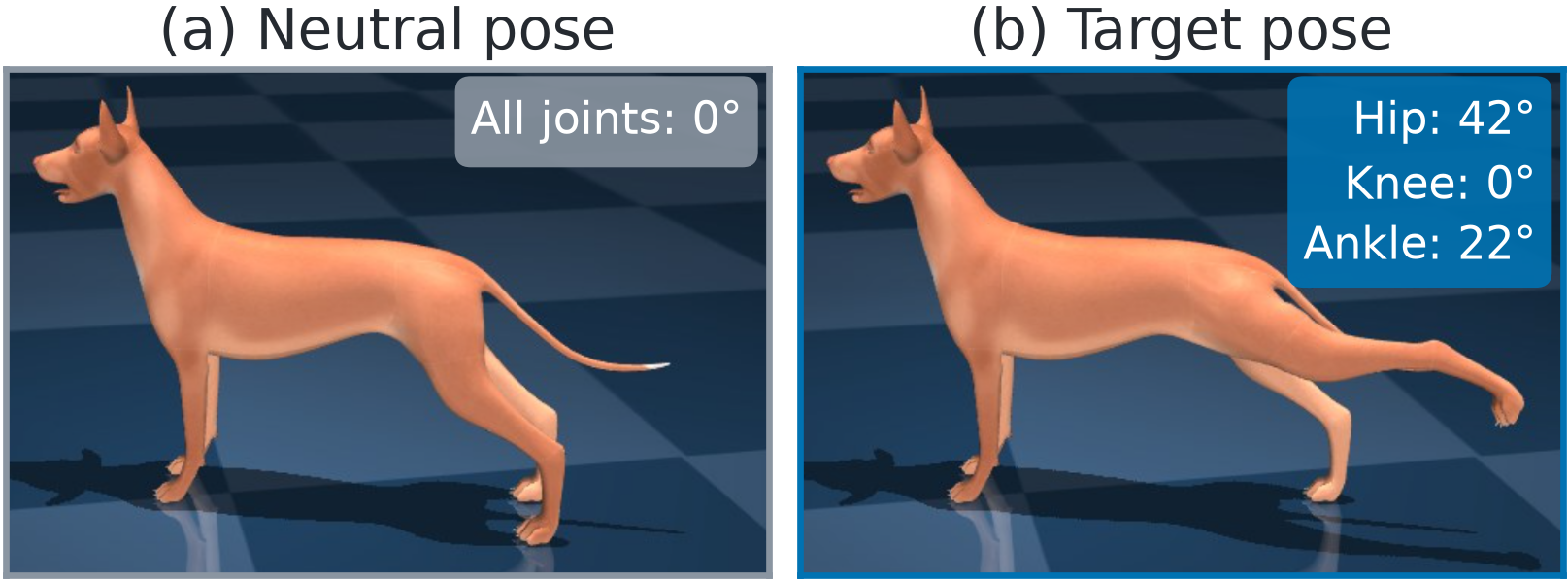}
    \caption{\textbf{Target back-left-leg configuration.} The neutral configuration sets all three joints to $0^\circ$, while the deployment-time target specifies hip, knee, and ankle angles of $42^\circ$, $0^\circ$, and $22^\circ$, respectively.}
    \label{fig:back_left_leg_target_pose}
\end{figure}

We constrain the back-left hip, knee, and ankle to target angles of $42^\circ$, $0^\circ$, and $22^\circ$, respectively, with a tolerance of $\pm16^\circ$ for each joint. We use a planning horizon of $H=4$ with the terminal critic $Q$ enabled. Figure~\ref{fig:back_left_leg_target_pose} visualizes the target configuration relative to the neutral pose. During MPC, the predicted joint angles are read directly from the imagined physical-state trajectory, and a penalty is applied whenever a candidate trajectory violates the prescribed tolerance band. No model parameter is updated and the constraint is introduced only through the deployment-time planning objective.

\begin{figure}[h]
    \centering
    \includegraphics[width=1.0\linewidth]{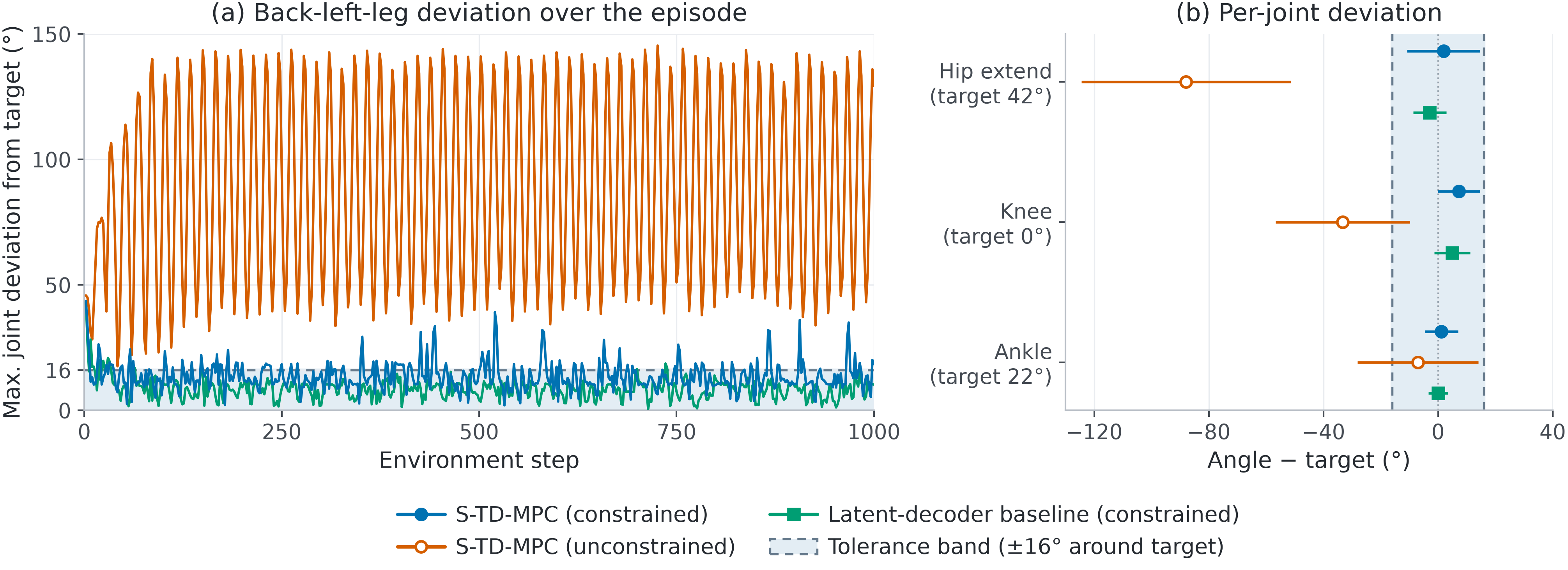}
    \caption{\textbf{Deployment-time back-left-leg joint constraint on Dog-Run.} Left: maximum deviation from the prescribed joint targets over the episode. The shaded region indicates the $\pm16^\circ$ tolerance. Right: per-joint deviation from the target configuration. Constrained S-TD-MPC and the latent-decoder baseline evaluate the joint constraint during MPC, while the unconstrained controller uses the original Dog-Run objective only.}
    \label{fig:back_left_leg_constraint_comparison_no_summary}
\end{figure}

Figure~\ref{fig:back_left_leg_constraint_comparison_no_summary} shows that the unconstrained controller largely ignores the prescribed configuration, with the back-left-leg joints repeatedly deviating far beyond the $\pm16^\circ$ tolerance. In contrast, constrained S-TD-MPC keeps the leg substantially closer to the target throughout the episode, with only occasional transient deviations during dynamic running motions. The per-joint statistics further show that the hip, knee, and ankle remain centered near their respective targets under constrained planning. The latent-decoder baseline can also enforce the constraint reasonably well, confirming that decoded states can in principle support joint-space constraints. It achieves a \textit{lower mean joint error} of $4.57^\circ$ than S-TD-MPC ($7.72^\circ$), but at a \textit{substantially lower return} ($303.4$ versus $513.0$). This highlights the task--constraint trade-off: stricter constraint satisfaction can come at the cost of degrading the original locomotion objective, while S-TD-MPC preserves considerably stronger running performance while still keeping the constrained joints close to the prescribed configuration.

\paragraph{Neck constraint.}
An interesting behavior emerges in the unconstrained Dog-Run controller: despite achieving high return, the dog's neck remains persistently bent to the right during running. We therefore test whether this posture can be corrected purely at deployment time by constraining the seven neck joints toward a neutral configuration, without retraining the model or changing the original locomotion objective. We use a planning horizon of $H=3$ with the terminal critic $Q$ enabled.

\begin{figure}[h]
    \centering
    \includegraphics[width=1.0\linewidth]
    {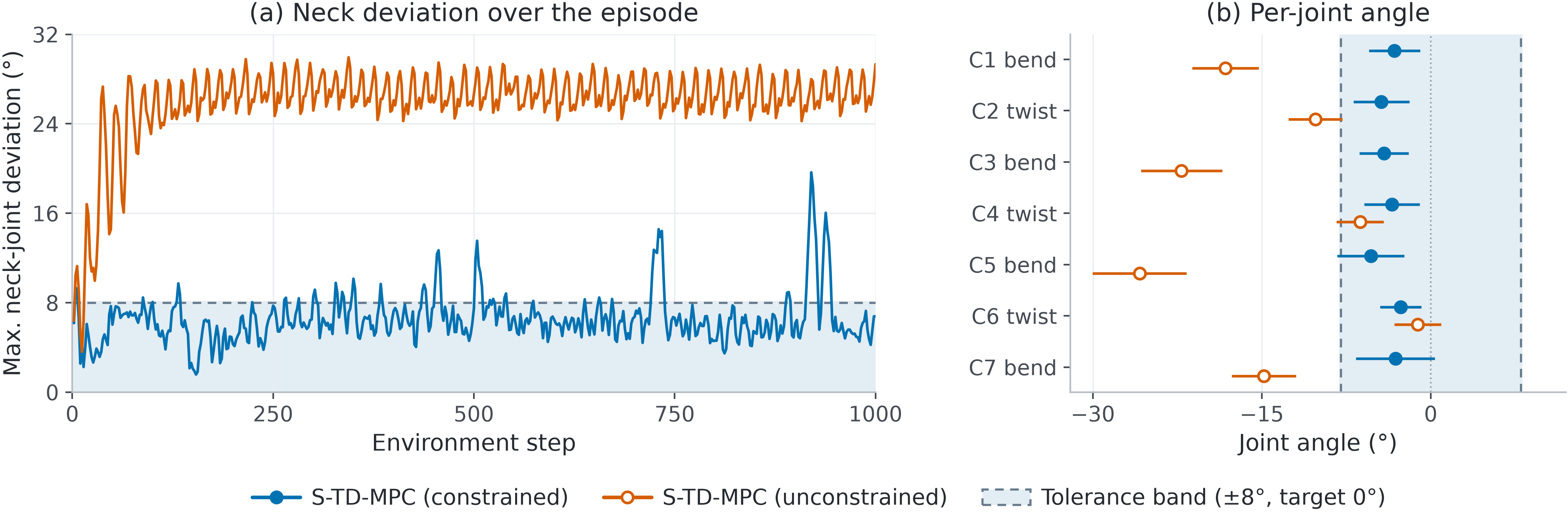}

    \caption{\textbf{Deployment-time neck constraint on Dog-Run.} Left: maximum neck-joint deviation over the episode for constrained and unconstrained S-TD-MPC. The shaded region denotes the $\pm8^\circ$ tolerance around the neutral configuration. Right: per-joint neck angles, showing that constrained planning keeps all seven neck joints close to the target pose.}
    \label{fig:head_constraint_comparison_no_summary}
\end{figure}

\begin{figure}[h]
    \centering
    \includegraphics[width=1.0\linewidth]
    {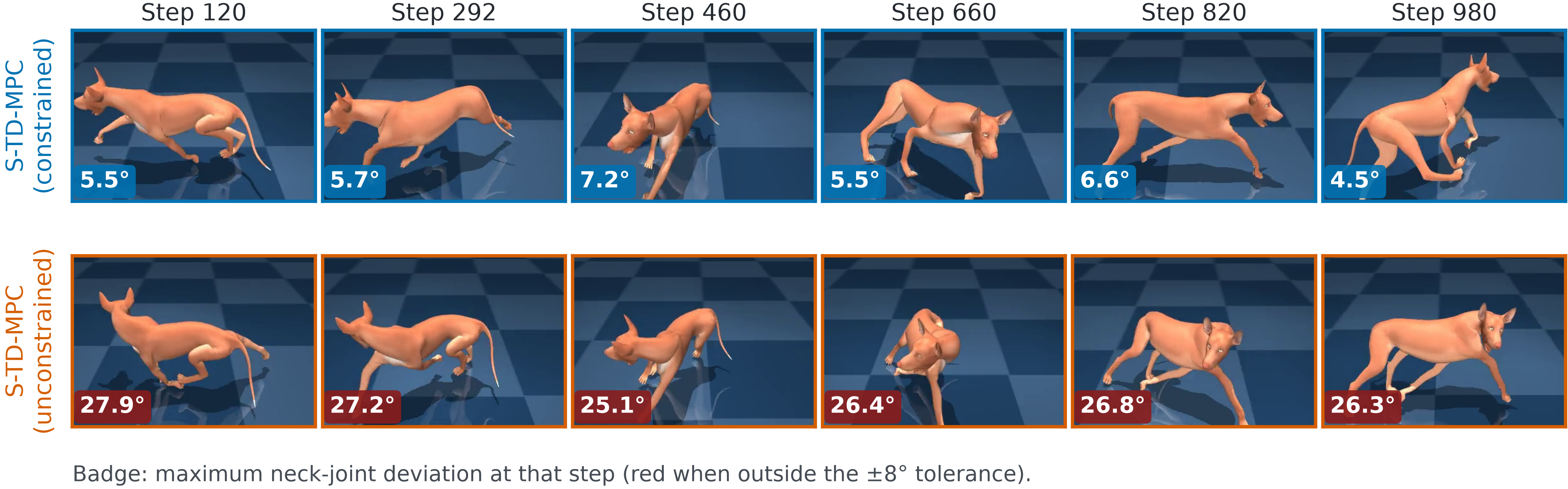}

    \caption{\textbf{Qualitative comparison under the neck constraint.} Representative frames from constrained and unconstrained Dog-Run trajectories. Constrained S-TD-MPC maintains a substantially straighter neck throughout running, while the unconstrained controller exhibits the characteristic bent-neck posture. The badges report the maximum neck-joint deviation at each frame.}
    \label{fig:head_constraint_frames}
\end{figure}

Figure~\ref{fig:head_constraint_comparison_no_summary} shows that the unconstrained controller maintains a large neck deviation of roughly $25$--$30^\circ$ throughout most of the episode, whereas constrained S-TD-MPC keeps the neck close to the prescribed $\pm8^\circ$ tolerance for most of the trajectory, with only occasional transient violations. The per-joint statistics show the same pattern: the unconstrained controller exhibits large systematic offsets across several neck joints, while constrained planning shifts them substantially closer to the target configuration. The constrained controller achieves a mean joint error of only $3.92\pm0.11^\circ$, while the return decreases from $891.51\pm10.06$ for the unconstrained controller to $726.9\pm25.3$. The qualitative frames in Fig.~\ref{fig:head_constraint_frames} further confirm that the robot can maintain a visibly straighter neck while continuing to run.

The smaller performance loss compared with the leg constraint suggests that the effect of a deployment-time constraint depends strongly on which state variables are constrained and how tightly they are coupled to the original task. Neck configuration plays a relatively minor role in generating the running motion, so it can be altered while largely preserving the learned locomotion behavior. In contrast, constraining task-critical joints such as the legs changes the mechanics required for propulsion and can force planning toward behaviors that are poorly represented in the training distribution. More generally, deployment-time constraints are likely to be easier to satisfy when they act on state dimensions that are weakly coupled to the task objective, whereas constraints on task-critical states can induce larger performance degradation and stronger out-of-distribution model use.

\paragraph{Implementation details.}
Both joint-space constraints are imposed only through the MPC objective, without retraining either world model. At every imagined step, a quadratic penalty is applied to deviations of the predicted joint angles from the prescribed targets, while the original learned Dog-Run reward and terminal critic remain active. S-TD-MPC evaluates this penalty directly on its predicted physical states, whereas the latent-decoder baseline first reconstructs the corresponding joint states from its latent rollout. Both settings use $512$ candidate trajectories, including $24$ policy-prior rollouts, $64$ elites, temperature $0.5$, and $10$ configured MPPI iterations. For the leg constraint, we use $H=4$, planner std range $[0.02,0.70]$, penalty coefficient $1.2$, and a $\pm16^\circ$ tolerance. For the neck constraint, we use $H=3$, std range $[0.05,0.85]$, coefficients $13$ for bending joints and $8$ for twisting joints, and a $\pm8^\circ$ tolerance. The terminal critic $Q$ is enabled in both joint-space constraint settings.

\subsection{Analytic Reward Evaluation}
\label{app:Analytic Reward Evaluation}
Explicit physical-state prediction also allows known task rewards to be evaluated directly on imagined trajectories. This recovers another standard advantage of model-based control: when the task objective is analytically specified, the controller can use it directly rather than learning a separate reward model. We therefore construct a known-reward variant of S-TD-MPC in which the learned reward network is removed and the original DMC reward function is evaluated directly on predicted physical states during planning and training. We study this variant on Dog-Run and Humanoid-Run.

\begin{figure}[h]
    \centering
    \includegraphics[width=0.6\linewidth]
    {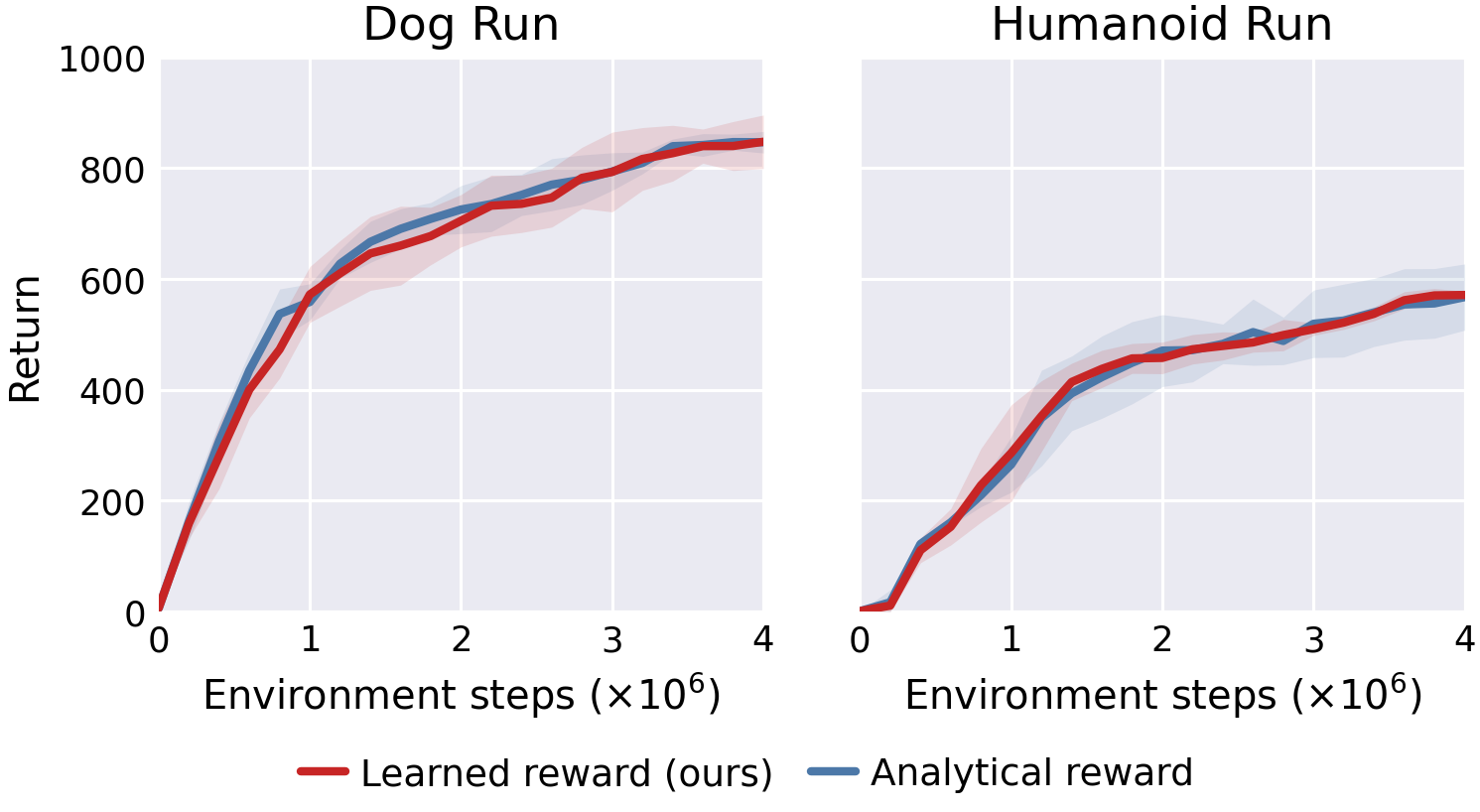}

    \caption{\textbf{Analytic versus learned reward models.} Training curves on Dog-Run and Humanoid-Run when S-TD-MPC uses either its learned reward model or the analytic DMC reward evaluated directly on predicted physical states. Solid lines denote the mean over three seeds and shaded regions indicate $\pm1$ standard deviation.}
    \label{fig:analytical_vs_mine}
\end{figure}

\paragraph{Results and analysis.}
Figure~\ref{fig:analytical_vs_mine} shows that replacing the learned reward model with the analytic reward does not yield a clear improvement in control performance on either task. Although the analytic reward provides exact knowledge of the task objective, the learned reward model in S-TD-MPC is already highly accurate: its relative reward prediction MAE is approximately $0.77\%$ on Dog-Run and $0.27\%$ on Humanoid-Run. Consequently, reward-model error is not a significant performance bottleneck in these experiments, leaving little room for the analytic reward to improve return. The main benefit is instead computational. As shown in Table~\ref{tab:known_reward_cost}, removing the reward network reduces the model size from $5.92$M to $5.21$M parameters on Dog-Run and from $5.09$M to $4.46$M on Humanoid-Run, while reducing training time from $19.9$ to $17.7$ hours and from $16.2$ to $14.9$ hours, respectively. Thus, explicit state prediction makes it possible to eliminate reward learning when the objective is known, reducing model complexity and training cost without sacrificing control performance.

\begin{table}[h]
    \centering
    \caption{Model size and wall-clock training time with learned and analytic rewards. Training time is averaged over three runs of 4M environment steps each.}
\label{tab:known_reward_cost}
    \small
    \setlength{\tabcolsep}{7pt}
    \renewcommand{\arraystretch}{1.08}

    \begin{tabular}{lcc|cc}
        \toprule
        & \multicolumn{2}{c}{Dog-Run}
        & \multicolumn{2}{c}{Humanoid-Run} \\
        \midrule
        \textit{Method}
        & Params (M) & Time (h)
        & Params (M) & Time (h) \\
        \midrule
        S-TD-MPC
        & 5.92 & 19.9
        & 5.09 & 16.2 \\
        Known-reward
        & 5.21 & 17.7
        & 4.46 & 14.9 \\
        \bottomrule
    \end{tabular}
\end{table}

\paragraph{Implementation details.}
The known-reward variant uses the same S-TD-MPC architecture, training procedure, planner, MPC-based value targets, policy distillation, and reanalysis settings, except that the learned reward head is removed and replaced by a fixed differentiable implementation of the corresponding DMC reward. During imagined rollouts, the analytic reward is evaluated directly from the predicted post-transition physical state and action. The same analytic reward is also used as reward-consistency supervision for the predicted states during training. All remaining hyperparameters are identical to the S-TD-MPC configuration in Table~\ref{tab:hyperparameters}. Each method is trained for $4$M environment steps over three seeds.


\begin{revblock}

\section{Comparison with Traditional State-Space Model-Based RL}
\label{app:state_space_comparison}

\begin{table}[h]
\centering

\revfigbox{%
\centering

\caption{\textbf{Comparison of S-TD-MPC with traditional state-space model-based RL methods.}
The table summarizes key differences in dynamics modeling, model usage, and learning mechanisms;
\ding{55} denotes that the component is not used.}
\label{tab:state_space_comparison}

\small
\begingroup
\setlength{\tabcolsep}{5pt}
\renewcommand{\arraystretch}{1.15}

\newcommand{\na}{\hfill\textcolor{black!50}{\ding{55}}\hfill\null}
\newcommand{\grp}[1]{\multicolumn{4}{@{}l}{\textit{\color{black!55}#1}} \\}
\newcommand{\grprule}{\arrayrulecolor{black!25}\midrule\arrayrulecolor{black}}

\newcolumntype{Y}{>{\hsize=0.92\hsize\centering\arraybackslash}X}
\newcolumntype{O}{>{\hsize=1.16\hsize\centering\arraybackslash}X}

\begin{tabularx}{\linewidth}{@{}>{\hspace{0.7em}}l Y Y O@{}}
\toprule

\multicolumn{1}{@{}l}{} &
\textbf{PETS}\newline{\scriptsize\color{black!55}\citep{chua2018deep}} &
\textbf{MBPO}\newline{\scriptsize\color{black!55}\citep{janner2019trust}} &
\textbf{S-TD-MPC (Ours)} \\

\midrule

\grp{World model}

Dynamics
& Probabilistic ensemble
& Probabilistic ensemble
& State + latent features \\

Auxiliary features
& \na
& \na
& Shared $z=h(\tilde{s})$ \\

\grprule

\grp{Planning \& control}

Model usage
& Online planning
& Short synthetic rollouts
& MPC with terminal value \\

Controller
& MPC (CEM)
& SAC policy
& MPPI + learned value \\

\grprule

\grp{Learning}

Value learning
& \na
& SAC critic
& MPC-based Bellman targets \\

Policy learning
& \na
& SAC objective
& MPC policy distillation \\

Reanalysis
& \na
& \na
& Selective MPC reanalysis \\

\bottomrule
\end{tabularx}

\endgroup
}

\end{table}

PETS \citep{chua2018deep} and MBPO \citep{janner2019trust}
also learn dynamics directly in the physical state space,
but differ from S-TD-MPC in how the learned model is used.
PETS uses probabilistic dynamics ensembles for online MPC,
while MBPO generates short model rollouts for off-policy policy learning.
In contrast, S-TD-MPC combines explicit physical-state prediction
and shared auxiliary latent features with MPC-based value learning,
policy distillation, and selective reanalysis.
Thus, our contribution is not direct state prediction itself,
but its integration into the TD-MPC framework while preserving
strong control performance and enabling downstream use of
physical-state predictions.

\end{revblock}


\begin{revblock}
\section{Additional DMC Suite Experiments}
\label{app:additional_dmc}
\end{revblock}

\begin{figure}[h]
    \centering
    \revfigbox{%
        \centering
        \includegraphics[width=\linewidth]{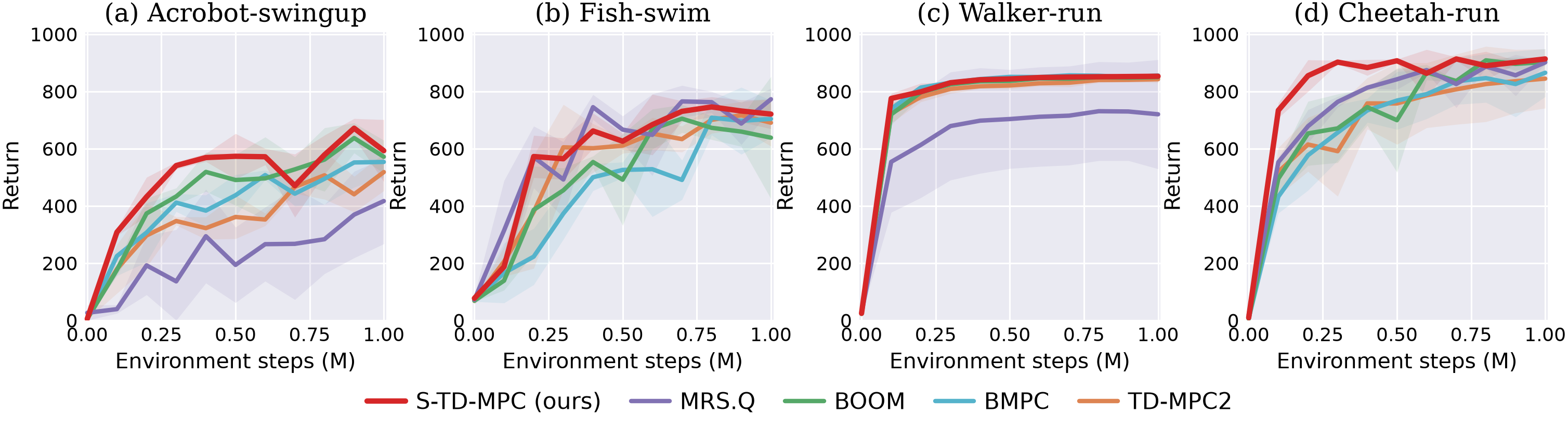}
        \caption{\rev{\textbf{Performance on four additional DMC tasks.} Learning curves over 1M environment steps. Solid lines show mean episodic return across three seeds, and shaded regions indicate $\pm1$ standard deviation.}}
        \label{fig:additional_dmc}
    }
    \vspace{-0.1cm}
\end{figure}

\rev{Our main experiments focus on seven challenging high-dimensional locomotion tasks from the Humanoid and Dog domains.
To further evaluate the generality of S-TD-MPC, we extend the evaluation to four additional DMC tasks: Acrobot-Swingup, Fish-Swim, Walker-Run, and Cheetah-Run.
These tasks cover different dynamical systems and control behaviors, including underactuated swing-up and locomotion across different embodiments.
We compare S-TD-MPC with the same four baselines used in the main experiments over 1M environment steps.}

\rev{Figure~\ref{fig:additional_dmc} shows that S-TD-MPC achieves competitive performance across all four additional tasks.
It performs particularly well on Acrobot-Swingup, Walker-Run, and Cheetah-Run, while remaining competitive with the baselines on Fish-Swim.
Together with the main results, these experiments demonstrate that S-TD-MPC generalizes across a broader range of dynamical systems and control tasks beyond high-dimensional Humanoid and Dog locomotion.}

\end{document}